\documentclass{article}

\usepackage{arxiv}

\usepackage[utf8]{inputenc} 
\usepackage[T1]{fontenc}    
\usepackage{hyperref}       
\usepackage{url}            
\usepackage{booktabs}       
\usepackage{amsfonts}       
\usepackage{nicefrac}       
\usepackage{microtype}      
\usepackage{graphicx}
\usepackage{natbib}
\usepackage{doi}

\usepackage{float}
\usepackage{amsthm, amssymb, amsmath}
\usepackage{bbm}

\def\eqref#1{equation~\ref{#1}}

\newtheorem{proposition}{Proposition}

\theoremstyle{remark}

\providecommand{\E}{\mathbb{E}}
\providecommand{\R}{\mathbb{R}}
\newcommand{\HX}{\mathcal{H}_X}
\newcommand{\PX}{\Pi_X}
\newcommand{\Fc}{\mathcal{F}}
\newcommand{\Cc}{\mathcal{C}}
\newcommand{\yhat}{\hat{y}}

\newcommand{\drep}{d_{\mathrm{rep}}}

\title{How Anchoring Shapes Attribution in Additive Tropical-Cyclone Intensity Forecasting}

\author{Cléa Mehnia Laouar\\
	Okinawa Institute of Science and Technology\\
	\texttt{c.laouar@oist.jp} \\
	\And
	Makoto Yamada \\
	Okinawa Institute of Science and Technology\\
	\texttt{makoto.yamada@oist.jp} \\
}

\date{}

\hypersetup{
pdftitle={stcf},
pdfsubject={q-cs.ML},
pdfauthor={Clea Laouar, Makoto Yamada},
}

\providecommand{\undertitle}{}
\providecommand{\headeright}{}

\begin{document}
\maketitle

\begin{abstract}
	Tropical cyclone intensity forecasts can draw on both a storm's recent pressure history and its  surrounding environment. Yet adding environmental context, such as satellite imagery or reanalysis data, does not necessarily improve a  forecasting model based on pressure alone. On two Western North Pacific tropical-cyclone datasets, standard early-concatenation and cross-attention fusion architectures degrade the shortest-lead predictions relative to pressure history alone, by up to $47\%$ in MAE, with no measurable benefit through $6$\,h. To limit this short-range degradation, we propose State-Correction Forecasting (StCF), which preserves an explicit pressure-history pathway and lets satellite or reanalysis context act through a gated additive correction. On both datasets, StCF stays close to the pressure-history model at the shortest lead time and outperforms it at longer ones. Beyond accuracy, StCF exposes each forecast as a two-term decomposition that is inspectable but not identified: any function of recent pressure history representable by the correction pathway can be transferred between the two terms without changing the forecast. In StCF, anchoring favours decompositions that keep the history pathway close to a pressure-history-only reference, and varying the anchor strength changes the raw decomposition by a factor of three while forecast skill changes by only about $0.1$\,hPa. At the reference anchor strength, approximately one quarter to one third of the correction energy is predictable from pressure history alone over $12$ to $24$\,h. We therefore adopt an $L^2$-orthogonal canonical decomposition and estimate it post hoc by subtracting the part of the fitted correction that can be predicted from recent pressure history. By construction, this \emph{purification} leaves every forecast unchanged. We show that no tested linear or nonlinear probe recovers appreciable residual dependence on recent pressure history from the purified correction, and that the strongest corrections retain their auditability pattern, while overall attribution statistics decrease modestly. More generally, making additive components explicit does not make their contributions well defined: attribution requires an explicit identifying convention whose empirical adequacy is checked.
\end{abstract}


\section{Introduction}
\label{sec:intro}

Recent pressure history is already a strong baseline for short-range
tropical-cyclone intensity forecasting\footnote{Throughout this paper and unless otherwise qualified, we use \textit{history} as shorthand for the preceding central-pressure observations, denoted $X$ below.}.
On the two Western North Pacific
datasets studied here, a small model using the preceding eight observations
improves on persistence by $27$--$29\%$ in MAE
(Table~\ref{tab:accuracy}). Intensity evolution also depends on the
surrounding atmospheric and oceanic environment
\citep{hendricks2019summary,leroux2018recent}, and environmental predictors
have long been used in statistical guidance
\citep{demaria1994statistical,demaria1999updated}. Recent deep learning models combine intensity history with satellite imagery or
reanalysis fields by feature concatenation or cross-attention
\citep{qu2025accurate,wang2025global,kitamoto2024machine,zhao2025tfa}. On our datasets, however,
fusing the two inputs does not improve the forecast at short lead times:
standard early-concatenation and cross-attention architectures are less
accurate than the history-only model at the shortest lead time, by up to
$47\%$ in MAE, and show no measurable benefit through $6$\,h. This
behaviour is consistent with reports that joint multimodal training can
underperform a strong unimodal branch \citep{huang2022modality,du2023uni}, which we take as motivation rather than as a mechanism established here. We therefore explore an alternative way of
combining the two sources of information, in which the strong history-based
forecast remains explicit and environmental context acts as a correction.

State-Correction
Forecasting (StCF) preserves the history-based prediction as an explicit
pathway, initialised from and softly anchored to an independently trained
history-only predictor, while environmental state acts through a gated
additive correction.  The design encodes a working hypothesis: recent pressure
should provide the primary short-range prediction, while context supplies a
complementary adjustment whose influence the model learns for each storm and
lead time. Section~\ref{sec:res-context} tests this hypothesis: StCF avoids the
short-horizon degradation of the tested fusion baselines while benefiting from
context at longer lead times.

This structure exposes two additive terms that an entangled fusion model does
not expose natively. However, the forecasting loss constrains only their sum:
any history-predictable function representable by the correction pathway can
be transferred between the two terms without changing the forecast. StCF therefore makes the decomposition explicit, but explicit
does not mean identified.

Anchoring acts directly on this underdetermined split by favouring history
pathways that remain close to the independent reference $g$. It can therefore
change how prediction is allocated between the history and correction
pathways even when the final forecast changes little. A first question is how strongly anchoring changes this allocation in practice, and whether the degree of compensation varies with anchor strength as predicted by the theory.

Because the architectural split is not uniquely determined, its raw components cannot by themselves be interpreted as unique attributions. We therefore also consider a canonical decomposition that depends only on the fitted predictor.
Following standard orthogonal
identifying conventions for additive decompositions with dependent inputs and
functional ANOVA \citep{stone1994use,hooker2007generalized},
we
adopt an $L^2$ convention that defines a unique canonical split in which the
correction contains no history-predictable component. We estimate this split
post hoc by projecting the fitted correction onto functions of the pressure
history and reassigning that component to the history pathway. This
purification leaves every forecast exactly unchanged. The resulting
correction is not a causal effect of environmental state, but it is a
better-defined attribution: within the capacity of the tested probe classes,
it contains no appreciable component recoverable from pressure history alone.
Our contributions are:
\vspace{-0.1in}

\begin{enumerate}
\item We introduce StCF, an asymmetric multimodal architecture that
  preserves the history-based prediction as an explicit pathway and
  incorporates environmental information through a gated correction. On two
  tropical-cyclone datasets, StCF avoids the short-horizon degradation of the
  tested fusion baselines while benefiting from context at longer lead
  times.

\vspace{-0.05in}  

\item We formulate the decomposition ambiguity in the StCF setting and show
how anchoring modulates compensation between the architectural pathways (Section~\ref{sec:theory}).

\vspace{-0.05in}  

\item We verify this behaviour empirically
(Sections~\ref{sec:res-sweep}--\ref{sec:res-redundancy}). The raw
decomposition changes by a factor of three across anchor weights while
forecast skill changes by only about $0.1$\,hPa, the measured compensation
varies with anchor strength as predicted by the theory, and approximately
one quarter to one third of the correction energy is predictable from
pressure history alone over $12$ to $24$\,h.

\vspace{-0.05in}  

\item We adopt an $L^2$-orthogonal convention to define a canonical
decomposition and estimate it by post-hoc purification. Forecasts are
unchanged, no tested linear or nonlinear probe recovers appreciable
residual history dependence, and the strongest corrections retain their
auditability pattern. We further characterise the distinct role of anchoring
in the canonical history component
(Section~\ref{sec:res-anchor}) and test whether canonicality can instead be
encouraged during training, finding no clear empirical advantage over
post-hoc purification (Section~\ref{sec:res-negative}).
\end{enumerate}
\section{Related work}

\paragraph{Tropical-cyclone intensity forecasting.}
Statistical intensity guidance has long combined recent storm evolution with
environmental predictors, most prominently in SHIPS
\citep{demaria1994statistical,demaria1999updated}. Recent machine-learning approaches exploit
satellite imagery, reanalysis or forecast fields, and historical intensity in
various combinations \citep{kitamoto2024machine,wang2025global,qu2025accurate}. These approaches
typically learn a joint representation or fusion of the available inputs.
StCF addresses the same forecasting setting with a different structural
assumption: the history-based forecast remains an explicit predictor, while
environmental information is restricted to a gated additive correction. Our
forecasting contribution is therefore not a new state representation, but an
asymmetric way of combining a strong history signal with higher-dimensional
context.

\vspace{-0.1in}

\paragraph{Multimodal fusion and modality competition.}
Multimodal learning commonly combines modality-specific representations
through early, late, attention-based or gated fusion
\citep{baltruvsaitis2018multimodal,tsai2019multimodal}. Joint multimodal training, however, need
not outperform the strongest unimodal branch. \citet{huang2022modality} analyse this phenomenon as modality competition, while
\citet{du2023uni} show that joint training can impair the learning of
modality-specific features. Gated multimodal architectures provide one way
to regulate how strongly different modalities affect a prediction
\citep{arevalo2017gated}. StCF adopts a deliberately asymmetric version of this
idea: the history pathway is never gated, and the learned gate controls only
the contextual correction. We use modality competition as motivation for
this design, rather than claiming it as the mechanism responsible for the
short-horizon behaviour observed here.

\vspace{-0.1in}

\paragraph{Explicit and interpretable additive architectures.}
A separate line of work makes model components explicit so that their
contributions can be inspected directly, including self-explaining neural
networks and neural additive models
\citep{alvarez2018towards,agarwal2021neural}. Such architectural transparency is
distinct from the question studied here. In StCF the two pathways are
observable by construction, but the forecasting objective constrains only
their sum. Consequently, visibility of the components does not by itself
establish that the contribution assigned to each component is unique. Our
analysis therefore concerns component identification rather than post-hoc
feature importance.

\vspace{-0.1in}

\paragraph{Identifiability and orthogonalisation in additive models.}
Non-uniqueness of additive decompositions, particularly under dependent
inputs, is closely related to classical functional-ANOVA constructions and
orthogonal identifying conventions
\citep{stone1994use,hooker2007generalized}. \citet{lengerich2020purifying} use post-hoc
functional-ANOVA purification to recover identifiable effects in fitted
additive models. Closely related ideas have been developed for
semi-structured neural networks: \citet{rugamer2024semi} project the deep
component onto the orthogonal complement of a structured predictor, while
\citet{rugamer2023new} proposes a non-invasive post-hoc
orthogonalisation that preserves the fitted prediction. Related
training-time approaches also penalise dependence between additive
components to reduce concurvity and self-cancellation
\citep{siems2023curve}.
Our use of $L^2$ orthogonalisation therefore builds on an established
identification principle rather than introducing orthogonal purification
itself. We apply it to a setting in which one pathway is anchored to an
independently trained predictor and the second is a contextual correction
that may also depend on the first modality. This structure lets us study a
different question: how anchoring changes the allocation of
history-predictable signal between the two pathways.
Proposition~\ref{prop:compensation} characterises how anchoring modulates this compensation, and the experiments test whether that prediction survives in
the coupled StCF architecture.
\section{State-Correction Forecasting}
\label{sec:stcf}

State-Correction Forecasting (StCF) is designed for settings in which one
modality already provides a strong forecast and additional context is expected
to be useful primarily as a correction. Full architectural and training
details are given in Appendix~\ref{app:model}.

\paragraph{Task.}
We forecast Western North Pacific tropical-cyclone minimum central pressure
at eight lead times $h\in\{3,6,\dots,24\}$\,h from the preceding eight
pressure observations $X$ and contextual state representations $Z$. The
context consists of frozen self-supervised embeddings of satellite imagery
for Digital Typhoon \citep{kitamoto2023digital} and cyclone-centred multi-level ERA5
temperature fields \citep{hersbach2023era5}; targets are best-track central
pressure.

\begin{figure}[t]
\centering
\includegraphics[width=0.8\textwidth]{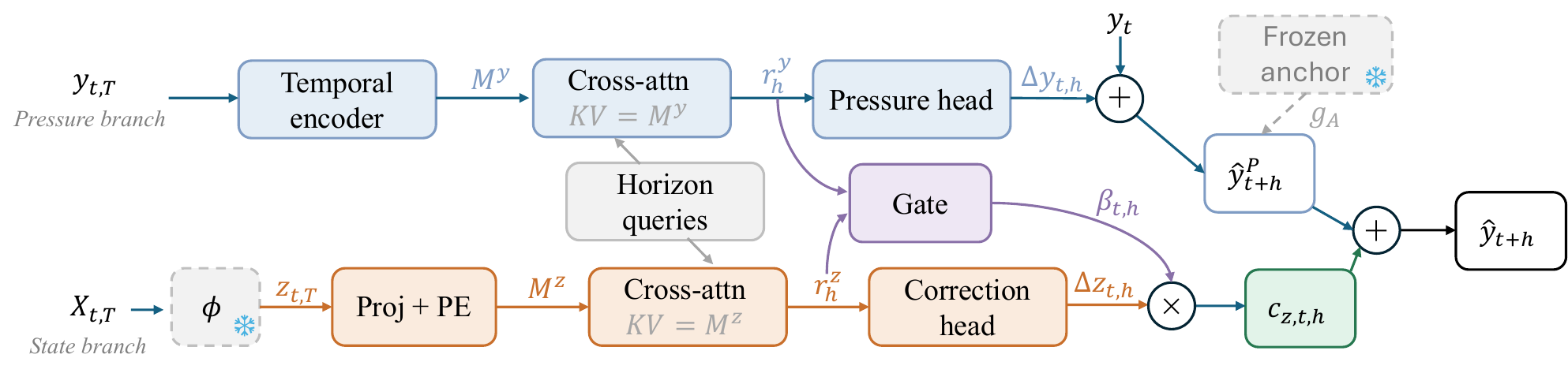}
\caption{State-Correction Forecasting. A trainable history pathway $f$ is
softly anchored to the frozen history-only predictor $g$, while a state
pathway contributes the gated correction
$c=\beta\,\Delta z$. The gate also reads the history representation.}
\label{fig:architecture}
\end{figure}

\paragraph{Model.}
StCF preserves the history predictor and lets context act through a gated
correction (Figure~\ref{fig:architecture}):
\begin{equation}
  \hat y_{t+h}
  =
  \underbrace{y_t+\Delta y_{t,h}}_{f(X)}
  +
  \underbrace{\beta_{t,h}\Delta z_{t,h}}_{c(X,Z)} .
  \label{eq:stcf}
\end{equation}
The history pathway $f$ predicts the change $\Delta y_{t,h}$ from the last
observation $y_t$ and is never gated. The state pathway proposes a correction $\Delta z_{t,h}$. The gate
$\beta_{t,h}\in(0,1)$ reads both representations, is initialised near zero,
and scales this correction.
Thus state information does not enter $f$, but
history can enter the correction through the gate. This explicit additive
structure separates the architectural history pathway from the contextual
correction and motivates the question studied in
Section~\ref{sec:theory}: whether that decomposition is uniquely determined.

\paragraph{Anchoring.}

To preserve the strong history-only predictor while allowing the contextual branch to improve the forecast, we initialise the history pathway from a separately trained predictor $g$ and softly anchor it during joint training.
\begin{equation}
  \mathcal L
  =
  \sum_h
  \left[
    \mathrm{SmoothL1}(\hat y_{t+h},y_{t+h})
    +
    \lambda_A\,
    \mathrm{SmoothL1}\!\left(f(X)_h,\mathrm{sg}[g(X)_h]\right)
  \right].
  \label{eq:anchor}
\end{equation}
The reference StCF configuration uses $\lambda_A=0.3$. We also study an
unanchored model, a fixed-reference variant
($f\equiv g$), an ungated additive correction, and shuffled-state controls,
in which each storm's state sequence is replaced by that of another storm
through a permutation fixed once per split, breaking the correspondence
between state and target storm. These variants probe the roles of anchoring, correction design and informative context in the experiments below.

\section{Theory: from explicit decomposition to canonical attribution}
\label{sec:theory}

StCF makes two components explicit: a pressure-based forecast and a contextual
correction. We study three related questions. First, is this architectural
split uniquely determined by the forecasting objective? Second, how does
anchoring affect the allocation between the two components? Third, if the
architectural split is not unique, how can a unique attribution nevertheless
be defined?
We first formalise the standard non-identifiability of the additive split
(Proposition~\ref{prop:orbit}) and introduce an orthogonal canonical
convention (Proposition~\ref{prop:canonical}). We then derive how anchoring
modulates the allocation of pressure-history-predictable signal between the
two pathways (Proposition~\ref{prop:compensation}). Proofs are in
Appendix~\ref{app:proofs}.

\subsection{Setting}

We analyse each forecast horizon separately. Fix one lead time $h \in \{3,6,\ldots,24\}$\,h and omit the $h$ subscript for readability. Let $X\in\mathbb R^8$
denote the eight past central-pressure observations, $Z$ the corresponding sequence of eight contextual
state representations, and $Y=y_{t+h}$ the scalar central-pressure target at the chosen horizon. We consider a
two-pathway additive predictor
\begin{equation}
  \hat y(X,Z)=f(X)+c(X,Z),
  \qquad
  f\in\Fc,
  \quad
  c\in\Cc,
  \label{eq:additive}
\end{equation}
where $\Fc$ and $\Cc$ denote the function classes representable by the
pressure and correction pathways, respectively. Thus $f\in\Fc$ is a function
of $X$ alone, whereas $c\in\Cc$ may depend jointly on $X$ and $Z$ because
the gate also reads the pressure representation. In StCF,
$f(X)=y_t+\Delta y_{t,h}$ and
$c(X,Z)=\beta(X,Z)\Delta z_{t,h}(Z)$.

Let $g\in\Fc$ be the independently trained pressure-history reference used to
initialise and to anchor $f$. We denote by $R(f,c)$ the expected forecasting
loss of the combined predictor and by $A(f)$ the penalty for deviation of the
pressure pathway from $g$:
\[
  R(f,c)
  =
  \E\!\left[
    \ell\!\left(f(X)+c(X,Z),Y\right)
  \right],
  \qquad
  A(f)
  =
  \E\!\left[
    \ell_A\!\left(f(X),g(X)\right)
  \right].
\]
The anchored objective is therefore
\[
  J_\lambda(f,c)
  =
  R(f,c)+\lambda A(f),
\]
where $\lambda\ge0$ controls the anchor strength. The case $\lambda=0$ is
unanchored, while $\lambda=\infty$ denotes the fixed-reference constraint
$f\equiv g$.

\subsection{Explicit does not mean unique}

If both pathways can represent the same function of $X$, that function can be
moved from one pathway to the other without changing their sum. The forecasting objective can therefore determine the final prediction without uniquely determining how that prediction is divided between the two pathways.

\begin{proposition}[Prediction identification does not imply component identification]
\label{prop:orbit}
Let $(f,c)\in\Fc\times\Cc$ and let $\delta$ be a function of $X$ such that
$f+\delta\in\Fc$ and $c-\delta\in\Cc$. Then, for any loss,
$(f+\delta,c-\delta)$ produces exactly the same prediction as $(f,c)$ and
therefore has the same forecasting risk $R$, while the two architectural
components change. Hence the forecasting objective identifies the split only
up to
\begin{equation}
  \mathcal S(f,c)
  :=
  \left\{
    \delta(X):
    f+\delta\in\Fc,\;
    c-\delta\in\Cc
  \right\}.
  \label{eq:orbit}
\end{equation}
\end{proposition}
Whenever the two pathways share an admissible $X$-dependent direction, that
component can therefore be reassigned between them without changing any
prediction. In StCF, the gate provides a mechanism through which such overlap
can arise. The anchor sweep of Section~\ref{sec:res-sweep} tests whether this
freedom matters in practice. StCF thus makes the decomposition explicit, but
the forecasting objective does not by itself make that decomposition unique.

\subsection{Canonical attribution by purification}

Because the architectural split is not unique, interpreting its two components
as attributions requires an identifying convention. We use an orthogonal
convention that assigns to the pressure component everything that is
predictable from $X$. Let $P$ denote the joint distribution of $(X,Z,Y)$ and work in $L^2(P)$.
Write $\HX$ for the closed subspace of square-integrable functions of $X$
alone, and let $  \PX u := \E[u\mid X] $
denote the orthogonal projection onto $\HX$.

\begin{proposition}[Canonical decomposition and purification]
\label{prop:canonical}
For any predictor $m\in L^2(P)$ there is a unique decomposition
$m=f^\circ+c^\circ$ satisfying $f^\circ\in\HX$ and $\PX c^\circ=0$, namely
\begin{equation}
  f^\circ=\PX m=\E[m\mid X],
  \qquad
  c^\circ=m-\PX m .
  \label{eq:canonical}
\end{equation}
If $m=f+c$ with $f\in\HX$, then
\begin{equation}
  f^\circ=f+\PX c,
  \qquad
  c^\circ=c-\PX c,
  \qquad
  \|c\|^2
  =
  \|c^\circ\|^2+\|\PX c\|^2 .
  \label{eq:pythagoras}
\end{equation}
\end{proposition}

Here $\PX c=\E[c\mid X]$ is the part of the fitted correction that is
predictable from the recent pressure observations. Purification reassigns
this component from $c$ to $f$ while leaving their sum, and therefore every
forecast, unchanged. The resulting correction $c^\circ$ may still depend on
both $X$ and $Z$; the identifying condition is only that its conditional mean
given $X$ is zero. The Pythagorean relation in
Equation~\ref{eq:pythagoras} quantifies how much correction energy is
reassigned.

Proposition~\ref{prop:canonical} is exact for the true conditional
expectation $\PX c = \E[c\mid X]$. In practice,
we estimate it with a regression
$\hat q(X)\approx\E[c\mid X]$ and form
\[
  \hat c^\circ=c-\hat q,
  \qquad
  \hat f^\circ=f+\hat q .
\]
Their sum remains exactly equal to $\hat y$, but the empirical purification
is only as accurate as the estimate $\hat q$. We therefore test its adequacy
with several linear and nonlinear probes in Section~\ref{sec:protocol}.


\subsection{What anchoring does to the split}

We now ask how anchoring affects the architectural allocation between the two
pathways. Relative to the independently trained pressure-history reference
$g$, the pressure pathway can move for two distinct reasons: it can improve on
an imperfect reference, and it can compensate for pressure-history-predictable
content already carried by the correction.
Define the pressure-pathway drift and the reference repair term as
\[
  d:=f-g,
  \qquad
  d_{\rm rep}:=\E[Y\mid X]-g.
\]
The first measures how far the learned pressure pathway moves from $g$; the
second is the improvement that an optimal predictor based on $X$ alone would
make over that reference.

For the following result, we consider squared forecasting and anchor losses,
$\ell(u,y)=\ell_A(u,y)=(u-y)^2$.

\begin{proposition}[Compensation under anchoring]
\label{prop:compensation}
Assume the pressure pathway can represent any function in $\HX$. For a fixed
correction $c$, the minimiser of $J_\lambda(\cdot,c)$ satisfies
\begin{equation}
  d_\lambda
  =
  \frac{d_{\rm rep}-\PX c}{1+\lambda},
  \qquad
  d^\circ_\lambda
  :=
  f^\circ-g
  =
  \frac{d_{\rm rep}}{1+\lambda}
  +
  \frac{\lambda}{1+\lambda}\PX c .
  \label{eq:compensation}
\end{equation}
The same first-order relations hold at a stationary point of the joint
functional objective when the two pathways can vary independently.
\end{proposition}

The first relation separates two effects. The term $d_{\rm rep}$ describes
repair of the reference $g$, whereas $-\PX c$ is compensation for the part of
the correction that is already predictable from $X$. Without anchoring
($\lambda=0$), the pressure pathway can fully express both terms. Increasing
$\lambda$ attenuates this movement by the factor $1/(1+\lambda)$; anchoring
therefore modulates the compensation rather than creating it.
The second relation describes the corresponding canonical pressure component.
For fixed $c$, its drift from $g$ moves from $d_{\rm rep}$ at $\lambda=0$
toward $\PX c$ as anchoring becomes arbitrarily strong. In the fixed-reference limit, the architectural pressure pathway satisfies $f=g$, but purification reassigns any pressure-history-predictable component of the correction to $f^\circ$. Consequently, $f^\circ-g=\Pi_X c$, which need not vanish.

Proposition~\ref{prop:compensation} characterises the functional relation expected when the pressure and correction terms are considered separately. In the implemented StCF network, the gate also reads the pressure representation, so the two terms are not parameterised independently. We therefore use Proposition~\ref{prop:compensation} as a quantitative prediction and test whether its compensation pattern is retained in the trained model.

Along a fixed-prediction orbit, anchoring favours architectural solutions whose
pressure pathway remains close to $g$, whereas purification selects the
orthogonal canonical decomposition. The two therefore play distinct roles.

\vspace{-0.1in}

\paragraph{Fixed reference.}
Fixing the pressure pathway to $g$ is not intrinsically incompatible with
canonicality or optimal prediction. If
$g=\E[Y\mid X]$ and the correction class can represent
$\E[Y\mid X,Z]-\E[Y\mid X]$, then $g$ together with that correction attains
the Bayes predictor and the correction is canonical. Any empirical cost of
the fixed-reference model therefore reflects departures from this ideal, such
as reference error, limited correction capacity, finite-sample effects or
optimisation. A formal statement is given in Appendix~\ref{app:tradeoff}.
\section{Experimental setup}
\label{sec:protocol}

All reported evaluations, forecasting and attribution alike, use held-out
test storms. Probes are fitted on
training storms, selected on validation storms, and applied once to test
storms; all model-comparison bootstraps are paired. Split, probe and estimator
details are given in Appendix~\ref{app:data}; model and training details are
in Appendix~\ref{app:model}.

\vspace{-0.1in}

\paragraph{Datasets, splits and seeds.}
Digital Typhoon covers 1987--2023 with $652/139/139$
train/validation/test storms; ERA5 covers 1980--2025 with $792/169/171$.
Splits are by storm identity and fixed across models and seeds. Every learned
model uses four seeds $\{42,1,2,3\}$; the anchor $g$ is the frozen seed-42
history-only model for each dataset. Forecast MAE is averaged over the eight
horizons $3$--$24$\,h. Attribution quantities are summarised at $h\ge12$\,h, where the correction is sufficiently large for energy-share quantities to be substantively interpretable; shorter horizons are additionally reported in absolute units in Appendix~\ref{app:purification-full}.

\vspace{-0.1in}

\paragraph{Forecasting comparison.}
StCF is compared with naive persistence ($\hat y_{t+h}=y_t$), the
history-only model (the anchor architecture trained alone), two standard
fusion baselines that combine the same pressure and state tokens, early
concatenation into a single sequence processed by a shared encoder
\citep{baltruvsaitis2018multimodal} and cross-attention between the two
\citep{tsai2019multimodal}, and the variants of Section~\ref{sec:stcf}. All learned models
predict each horizon as a residual over the last observation and differ only
in how that residual is computed; architectures are in Appendix~\ref{app:model} and model sizes are in
Appendix~\ref{app:sizes}. Accuracy is the MAE in hPa, per horizon and
averaged over the eight horizons; differences between models are assessed
with a paired, storm-clustered percentile bootstrap ($R=10{,}000$ test-storm
resamples, $95\%$ intervals
Appendix~\ref{app:bootstrap}).

\vspace{-0.1in}

\paragraph{Estimating and testing the canonical correction.}
We estimate $\hat q(X)\approx\E[c\mid X]$ with a ridge probe on fixed features
of the eight-value history, including raw history, frozen-anchor
representations and random Fourier features. The ridge is fitted on training
storms with its regularisation selected on validation storms. Three nonlinear
controls (two MLPs of different capacity and an RBF kernel ridge) use the
same train/validation/test discipline; exact feature definitions and
hyperparameters are in Appendix~\ref{app:probes}. We then form
\[
  \hat c^\circ=c-\hat q,\qquad
  \hat f^\circ=f+\hat q ,
\]
which preserve $\hat y$ exactly. We report the energy share
$R_h=\|\hat q\|^2/\|c\|^2$, $\mathrm{RMS}\,\hat q$ in hPa, the Pythagorean
residual of~\eqref{eq:pythagoras}, and residual history predictability
$R^2(X\to\hat c^\circ)$. The latter is measured with newly fitted probes of
each class using $\hat c^\circ$ as the target, providing an empirical adequacy
test of the estimated canonical correction.

\vspace{-0.1in}

\paragraph{Testing compensation.}
The repair term $\drep=\E[Y\mid X]-g$ is unobserved. We estimate it from the
shuffled-state control trained at $\lambda_{\rm sh}=0.3$:
\begin{equation}
  \hat d_{\rm rep}
  =(1+\lambda_{\rm sh})d_{\rm sh}+\hat q_{\rm sh},
  \label{eq:drep-proxy}
\end{equation}
averaged over its four seeds and paired by sample. The same proxy is used
throughout the anchor sweep because $\drep$ does not depend on the anchor
weight. For each horizon we regress $d$ jointly on
$(\hat d_{\rm rep},\hat q)$ with an intercept and report the coefficient
$b_q$ on $\hat q$, whose idealised value under
Proposition~\ref{prop:compensation} is $-1/(1+\lambda_A)$.

\vspace{-0.1in}

\paragraph{Uncertainty and loss.}
Seed-to-seed variation over the four training seeds is reported as mean
$\pm$ std and is the primary uncertainty for attribution quantities. The same
storm-clustered bootstrap is used for attribution comparisons
($R=2{,}000$); storms, not seeds, are resampled, so these intervals
understate the uncertainty of quantities dominated by seed variation. Empirical history-only drift and disagreement
provide reference scales for attribution uncertainty
(Appendix~\ref{app:floor}). Training uses SmoothL1; its transition lies far
in the residual tail, so the squared-loss analysis of
Section~\ref{sec:theory} is a close approximation over the bulk of the
training objective (Appendix~\ref{app:loss}).

\section{Results}
\label{sec:results}

We first evaluate the forecasting behaviour of StCF
(Section~\ref{sec:res-context}). We then examine how its explicit
history/correction decomposition should be interpreted: the split moves
strongly with the anchor weight (Section~\ref{sec:res-sweep}) through the
compensation predicted by Proposition~\ref{prop:compensation}
(Section~\ref{sec:res-compensation}); a substantial part of the correction is
predictable from history (Section~\ref{sec:res-redundancy}), and purification
removes this component without changing the forecast
(Section~\ref{sec:res-purification}). Finally, we examine how anchoring affects
the canonical history component (Section~\ref{sec:res-anchor}) and whether
canonicality should instead be encouraged during training
(Section~\ref{sec:res-negative}).

\subsection{StCF preserves short-horizon skill while exploiting context}
\label{sec:res-context}

Table~\ref{tab:accuracy} shows the aggregate forecasting results. StCF
improves over the history-only model by $0.61$\,hPa on Digital Typhoon and
$0.62$\,hPa on ERA5, and is more accurate than, or not significantly
different from, the best tested fusion baseline. The key difference is at
short horizons: at $3$\,h, the fusion baselines are $0.43$--$0.47$\,hPa
worse than the history-only model on Digital Typhoon and
$0.11$--$0.21$\,hPa worse on ERA5, whereas StCF is only $0.04$\,hPa worse on
Digital Typhoon and statistically indistinguishable on ERA5. Its advantage
over the history-only model then grows with lead time, reaching about
$0.42$\,hPa at $12$\,h on both datasets. Per-horizon results are reported in
Appendix~\ref{app:horizons}.

\vspace{-0.1in}

Shuffling the state returns the reference StCF architecture to history-only
accuracy within $0.01$\,hPa on both datasets. Because the correction pathway
remains present, this is not a pure parameter-count control, but it supports,
for this architecture, that the forecasting gain comes from informative
state rather than from the added branch alone. Having established that the
context contributes useful predictive signal, we next ask how that signal is
allocated between the two additive pathways.

\begin{table}[t]
\centering
\small
\caption{Aggregate test MAE (hPa, mean $\pm$ std over four seeds; unweighted
average over the eight horizons). * marks a statistically significant
advantage for StCF under the paired storm-level bootstrap
(Appendix~\ref{app:aggregate-bootstrap}); (n.s.) a non-significant difference.}
\label{tab:accuracy}
\begin{tabular}{lcc}
\toprule
Model & Digital Typhoon & ERA5 \\
\midrule
Persistence          & $6.64$         & $5.85$ \\
Pressure history     & $4.70\pm0.01$* & $4.29\pm0.01$* \\
Early concatenation  & $4.31\pm0.04$* & $3.72\pm0.02$ (n.s.) \\
Cross-attention      & $4.21\pm0.10$* & $3.77\pm0.05$* \\
Shuffled state       & $4.69\pm0.01$* & $4.28\pm0.01$* \\
StCF                 & \textbf{4.09$\pm$0.03}  & \textbf{3.67$\pm$0.03} \\
\bottomrule
\end{tabular}
\end{table}

\subsection{The anchor weight controls the decomposition far more than forecast skill}
\label{sec:res-sweep}

\begin{figure}[t]
\centering
\includegraphics[width=1\textwidth]{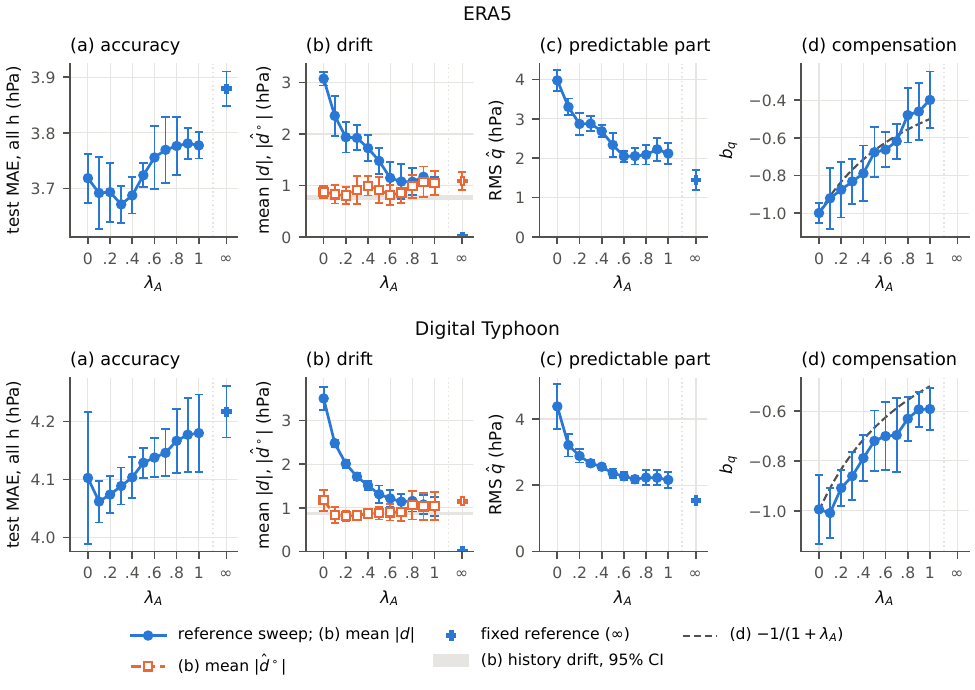}
\caption{Effect of anchor strength on forecast skill and decomposition for the
reference StCF architecture (four seeds).
(a) Test MAE over all horizons.
(b) Raw history drift $\mathrm{mean}|d|$ and canonical history drift
$\mathrm{mean}|\hat d^\circ|$, with the history-only reference scale.
(c) RMS magnitude of the history-predictable correction $\hat q$.
(d) Compensation coefficient $b_q$ together with the idealised prediction
$-1/(1+\lambda_A)$.
Attribution panels use $h\ge12$\,h; error bars denote seed standard
deviation. The fixed-reference model is shown at $\lambda_A=\infty$ and has
no $b_q$ because $d\equiv0$.
}
\label{fig:central}
\end{figure}

Proposition~\ref{prop:orbit} says that the forecasting risk cannot
distinguish decompositions that differ by an $X$-dependent component shared by the two pathways.
This suggests that a hyperparameter favouring different representatives may
move the architectural split much more than forecast skill. We test this by
training the reference StCF architecture under its original schedule at
eleven anchor weights $\lambda_A\in\{0,0.1,\ldots,1\}$, four seeds each.
Figure~\ref{fig:central} shows that increasing $\lambda_A$ changes the split
far more than skill. At $h\ge12$\,h, $\mathrm{mean}|d|$ falls from $3.08$ to
$1.08$\,hPa on ERA5 and from $3.50$ to $1.03$\,hPa on Digital Typhoon between
$\lambda_A=0$ and $1$; the history-predictable correction
$\mathrm{RMS}\,\hat q$ and its energy share fall similarly. Over the same
sweep MAE changes by only about $0.1$\,hPa, while
$\mathrm{mean}|\hat d^\circ|$ remains roughly $0.8$--$1.2$\,hPa, comparable
to the independently trained history-only reference scale.

Moving from $\lambda_A=0$ to $\lambda_A=0.3$ reduces the raw drift by $38\%$
on ERA5 and $51\%$ on Digital Typhoon. The corresponding change in
all-horizon MAE is small: $\lambda_A=0$ is worse by $0.047$\,hPa on ERA5
(paired interval $[0.014,0.083]$, excluding zero) and by $0.014$\,hPa on Digital Typhoon
(interval $[-0.037,0.068]$, including zero). Models of nearly equal skill
thus realise substantially different decompositions as the anchor weight
changes. Because the models are trained separately, they are not literally
two points on the same fixed-prediction orbit; they are models with similar aggregate forecast accuracy, which is the form in which the ambiguity of
Proposition~\ref{prop:orbit} appears empirically. Full sweep values are in
Appendix~\ref{app:sweep-full}.

\subsection{The history pathway compensates the redundant correction}
\label{sec:res-compensation}

We test Proposition~\ref{prop:compensation} with the joint regression
\[
d=a+b_{\rm rep}\hat d_{\rm rep}+b_q\hat q+\varepsilon,
\]
where $\hat d_{\rm rep}$ is the repair proxy of
Section~\ref{sec:protocol}. The idealised coefficient on the
history-predictable correction is $b_q=-1/(1+\lambda_A)$. The estimated
$b_q$ follows this prediction closely (Figure~\ref{fig:central}d). At
$\lambda_A=0$, $b_q=-1.0$ on both datasets, as predicted. At the reference
$\lambda_A=0.3$, it is $-0.83\pm0.12$ on ERA5 and $-0.86\pm0.10$ on Digital
Typhoon, compared with the idealised $-0.77$, and its magnitude decreases
systematically with $\lambda_A$. Thus, as anchoring weakens, the history pathway more strongly offsets the history-predictable component carried by the correction.

Because $b_q$ is estimated jointly with a noisy proxy for the unobserved
repair term, we interpret it conditionally on this regression specification. The full sweep values and the repair-proxy check are in Appendix~\ref{app:sweep-full}.

\subsection{A quarter to a third of the correction energy is history-predictable}
\label{sec:res-redundancy}

Proposition~\ref{prop:canonical} decomposes the correction into a canonical
part and a history-predictable part $\PX c$, whose energy is
$\|c\|^2-\|c^\circ\|^2$. We estimate the size of this component. At the
reference $\lambda_A=0.3$, $25$--$33\%$ of the correction energy over
$12$ to $24$\,h is predictable from the eight-value pressure history alone
(Table~\ref{tab:purification}, Appendix~\ref{app:purification-full}). This
conclusion is not specific to the primary ridge probe: two MLPs and an RBF
kernel ridge recover nearly the same history dependence
(Figure~\ref{fig:purification}, left). The estimated Pythagorean
decomposition of~\eqref{eq:pythagoras} holds to within $4\%$ on test data,
consistent with the approximation error introduced by estimating the
projection.

Thus a substantial fraction of the architectural correction is not uniquely
context-specific: it can already be predicted from the pressure history. The
next section removes this component and evaluates the resulting canonical
correction.

\subsection{Purification recovers canonical attribution within probe capacity}
\label{sec:res-purification}

\begin{figure}[t]
\centering
\includegraphics[width=0.85\textwidth]{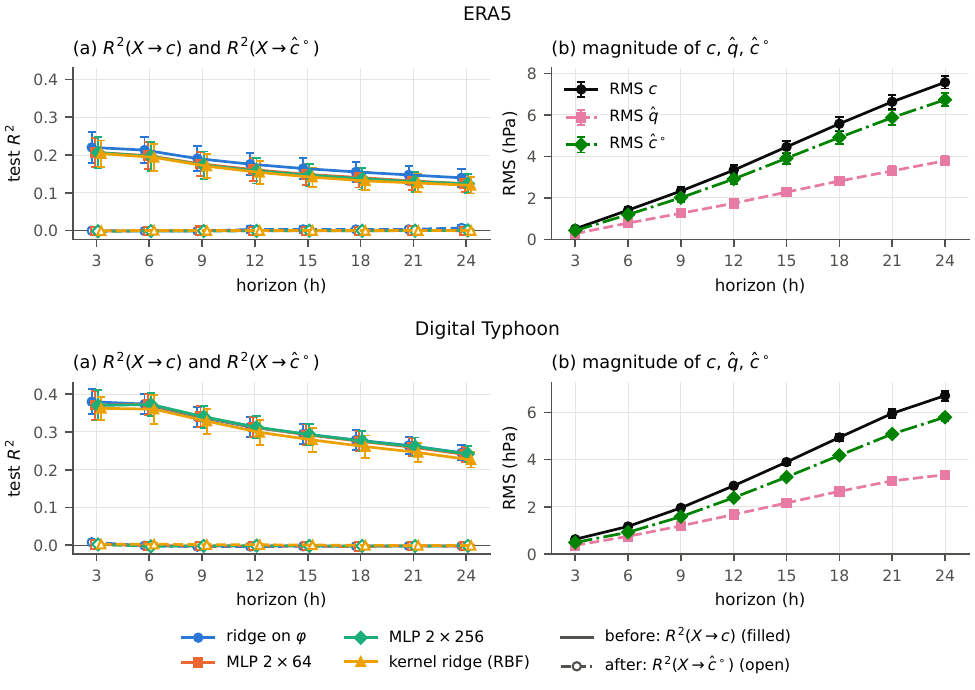}
\caption{Purification at $\lambda_A=0.3$. Left: history predictability of the
correction before (solid) and after (dashed) purification for four probe
classes. Right: RMS of $c$, its estimated history-predictable component
$\hat q$, and $\hat c^\circ$. Error bars are seed std.}
\label{fig:purification}
\end{figure}

Proposition~\ref{prop:canonical} gives the canonical split. We assess the adequacy of its empirical estimate using two criteria: the forecast should be reproduced exactly, and no tested probe should
recover appreciable history dependence from $\hat c^\circ$. Both hold. The
sum $\hat f^\circ+\hat c^\circ$ equals $\hat y$ to
numerical precision, and on
$\hat c^\circ=c-\hat q$ every tested linear or nonlinear probe has test
$R^2\le0.005$ on both datasets (Figure~\ref{fig:purification}, left). The
purified correction is not small: it retains approximately $6$--$7$\,hPa RMS
at $24$\,h out of the $7$--$8$\,hPa of the raw correction
(Figure~\ref{fig:purification}, right). Thus no tested probe explains more
than $0.5\%$ of the variance of the purified correction from history,
consistent with the canonical convention within the capacity of the tested
probe classes, while most of the correction magnitude remains.

The auditability statistic itself depends on the decomposition. A correction
is called \emph{aligned} relative to the error remaining after the history
pathway; purification changes this reference from $f$ to
$\hat f^\circ=f+\hat q$ while leaving the forecast unchanged. For each sample, we define alignment and error reduction as
\[
\mathrm{Alignment} = \mathbbm{1}
\big[\operatorname{sign}(c)=\operatorname{sign}(Y-f)\big],
\qquad
\Delta E = |Y-f|-|Y-(f+c)|.
\]
After purification, these quantities are evaluated by replacing
$(f,c)$ with $(\hat{f}^{\circ},\hat{c}^{\circ})$,
while the forecast remains unchanged. Empirically,
overall alignment decreases from $66.5\%$ to $64.3\%$ on ERA5 and from
$67.5\%$ to $63.7\%$ on Digital Typhoon; the reassigned component $\hat q$
is itself aligned with the raw history-path error in about $61\%$ of samples.
Attribution statistics therefore depend on the decomposition convention, and
we evaluate them on the canonical one.

On the canonical correction, the strongest corrections retain the same
auditability pattern (Table~\ref{tab:auditability}). Among the top $1\%$,
alignment is $95.2\%$ on ERA5 and $89.6\%$ on Digital Typhoon, compared with
$96.0\%$ and $91.6\%$ before purification. Mean error reduction in the top
groups decreases by $13$--$20\%$ but remains several times the overall value.
Thus, larger canonical corrections remain substantially more often directed
toward the target, now for a component from which the tested probes recover
negligible history dependence.

\begin{table}[t]
\centering
\small
\caption{Auditability before and after purification (test, mean $\pm$ std over
four seeds). Corrections are ranked by magnitude within each seed. Alignment
is sign agreement with the remaining error; $\Delta E$ is error reduction.}
\label{tab:auditability}
\begin{tabular}{ll cc cc cc}
\toprule
 & & \multicolumn{2}{c}{Alignment (\%)} &
 \multicolumn{2}{c}{Mean $\Delta E$ (hPa)} &
 \multicolumn{2}{c}{Mean $|\cdot|$ (hPa)}\\
\cmidrule{3-4}\cmidrule{5-6}\cmidrule{7-8}
 & & raw $c$ & $\hat c^\circ$ &
 raw $c$ & $\hat c^\circ$ &
 raw $c$ & $\hat c^\circ$\\
\midrule
ERA5 & all
 & $66.5\pm2.0$ & $64.3\pm0.3$
 & $0.78\pm0.09$ & $0.63\pm0.02$
 & $2.51\pm0.09$ & $2.21\pm0.07$\\
 & top 10\%
 & $86.7\pm1.6$ & $84.1\pm1.1$
 & $4.82\pm0.48$ & $3.85\pm0.18$
 & $11.83\pm0.69$ & $10.27\pm0.65$\\
 & top 1\%
 & $96.0\pm2.3$ & $95.2\pm1.8$
 & $12.54\pm0.87$ & $10.84\pm0.95$
 & $25.35\pm1.77$ & $23.27\pm1.82$\\
\midrule
Digital Typhoon & all
 & $67.5\pm0.3$ & $63.7\pm0.7$
 & $0.79\pm0.01$ & $0.60\pm0.03$
 & $2.55\pm0.11$ & $2.06\pm0.07$\\
 & top 10\%
 & $85.7\pm1.8$ & $83.8\pm1.9$
 & $4.29\pm0.19$ & $3.73\pm0.22$
 & $10.30\pm0.32$ & $8.85\pm0.19$\\
 & top 1\%
 & $91.6\pm2.3$ & $89.6\pm2.6$
 & $10.39\pm0.34$ & $9.04\pm0.68$
 & $18.49\pm1.03$ & $17.04\pm0.59$\\
\bottomrule
\end{tabular}
\end{table}

\subsection{What anchoring does to the history component}
\label{sec:res-anchor}

The second relation of Proposition~\ref{prop:compensation} says that
anchoring pulls the architectural pathway $f$ toward $g$ but need not keep
the canonical component $f^\circ$ there: for fixed $c$, the canonical drift
$d^\circ$ moves from the repair term at $\lambda=0$ toward the
history-predictable part of the correction, $\PX c$, as
$\lambda\to\infty$. The anchor sweep of Section~\ref{sec:res-sweep} provides
the empirical analogue of this transition on separately retrained reference
models (Table~\ref{tab:sweep}, Appendix~\ref{app:sweep-full}).

At the reference weight $\lambda_A=0.3$, the canonical history component
$\hat f^\circ$ is statistically level with the independently trained anchor
as a history-only forecaster: its all-horizon MAE difference from $g$ is
$+0.000\,[-0.032,+0.032]$\,hPa on ERA5 and $+0.010\,[-0.021,+0.042]$\,hPa
on Digital Typhoon (Table~\ref{tab:history-components},
Appendix~\ref{app:purification-full}). Its drift $\mathrm{mean}|\hat d^\circ|$
at $h\ge12$\,h is $0.91$ and $0.82$\,hPa, respectively, close to the
seed-to-seed reference scales of independently trained history-only models
($0.77$ and $0.87$\,hPa; Table~\ref{tab:sweep}); on ERA5, the remaining
difference is consistent with the mean offset discussed in
Appendix~\ref{app:offset}. The raw history branch $f$, by contrast, is
$0.15$ and $0.20$\,hPa worse than $g$ as a forecaster
(Table~\ref{tab:history-components}), consistent with the compensation it
carries.

The canonical drift is smallest at intermediate anchor weights and increases
toward the fixed-reference end of the sweep on both datasets. At
$\lambda_A\ge1$, $\mathrm{mean}|\hat d^\circ|$ reaches approximately
$1.05$--$1.08$\,hPa on ERA5 and $1.05$--$1.15$\,hPa on Digital Typhoon,
above the corresponding history-only reference scales. This pattern is consistent with Proposition~\ref{prop:compensation}, derived for a fixed correction: as the architectural branch
is forced toward $g$, it compensates less for history-predictable content in
the correction, and purification reassigns that content to
$\hat f^\circ$. At the unanchored end, $\lambda_A=0$, the canonical drift is
near the reference scale on ERA5 ($0.87$ versus $0.77$\,hPa) but higher on
Digital Typhoon ($1.17\pm0.24$ versus $0.87$\,hPa), consistent with the
repair term remaining in the canonical history component.

Anchoring therefore controls the architectural history pathway $f$, but
stronger anchoring does not necessarily bring the canonical history component
$\hat f^\circ$ closer to $g$. At the reference weight, $\hat f^\circ$
happens empirically to lie close to a strong independent history predictor;
this is an observed property of the fitted model, not a consequence of
anchoring alone.

Anchoring also does not incur an accuracy cost over the
$\lambda_A=0$ to $0.3$ comparison: test MAE changes by
$-0.047$\,hPa on ERA5 and $-0.014$\,hPa on Digital Typhoon
(Section~\ref{sec:res-sweep}), corresponding to an improvement on ERA5 and no
measurable effect on Digital Typhoon. Its empirical role is therefore to
regularise the architectural history pathway, while canonical attribution is
provided by purification.

\subsection{Why not impose canonicality during training?}
\label{sec:res-negative}

Post-hoc purification enforces the canonical convention without changing the
forecast. 
Related work has considered enforcing identifiability during
training, including orthogonalisation of structured and neural components
\citep{rugamer2024semi} and regularisation against dependence between
additive components \citep{siems2023curve}. We therefore test whether a
similar training-time constraint can produce a nearly canonical correction
in the StCF setting.
We test this with a
history-aware correction head that reads the pressure representation
explicitly and add a penalty on the history-predictable component of the
correction. Because this head differs from the reference StCF correction
head, we compare the penalised model C1 with the otherwise identical
unpenalised model C0, so that C1$-$C0 isolates the effect of the
orthogonality constraint (Appendix~\ref{app:pilots}).

The penalty reduces $\mathrm{RMS}\,\hat q$ by about a factor of four and
brings $R_h$ to $0.02$--$0.04$ at informative horizons, but does not reach
the canonical target uniformly on ERA5 ($R_h>0.03$ at some horizons from
$18$ to $24$\,h). Relative to C0, it costs
$+0.064\,[+0.030,+0.097]$\,hPa on ERA5 and has no measurable accuracy effect
on Digital Typhoon.

Post-hoc purification has a simpler guarantee: it leaves the fitted predictor
exactly unchanged and reaches the canonical convention within the capacity
of the tested probes. In these experiments, imposing orthogonality during
training therefore offers no clear empirical advantage over post-hoc
purification.

\section{Discussion and limitations}

\vspace{-0.1in}

\paragraph{Implications for interpretable architectures.}
A model can expose its internal components without making their individual
contributions unique. This distinction matters for residual, late-fusion and
other additive architectures often treated as interpretable by construction.
In StCF, anchoring regularises how prediction is allocated across the
architectural pathways, whereas purification defines the canonical
attribution. Component visibility alone is therefore insufficient; their
individual contributions must also be identified.

\vspace{-0.1in}

\paragraph{Operational interpretation.}
The total departure from the independently trained pressure-history reference,
$c_{\rm eff}=\hat y-g$, is identified regardless of how the two pathways divide
that prediction. Because $d=f-g$ is a function of $X$, the canonical
correction satisfies
$c^\circ=c_{\rm eff}-\Pi_X c_{\rm eff}$ and is therefore the part of that
departure that cannot be predicted from the recent pressure observations.
Under our convention, $\hat c^\circ$ is consequently the appropriate
correction to audit rather than the raw architectural correction, but direct comparison between the two remains possible. 

\vspace{-0.1in}

\paragraph{Limits of the estimated attribution.}
The canonical decomposition is exact for the true conditional expectation
$\E[c\mid X]$, but its empirical
estimate depends on how well the probes approximate it. Our claim
is therefore limited to the tested probe classes. The convention is also based
on an $L^2$ conditional mean whereas forecasting accuracy is evaluated by MAE,
which explains the ERA5 offset discussed in Appendix~\ref{app:offset}.
Finally, per-sample attributions vary across independently trained models at
the order of $1$--$2$\,hPa at longer horizons
(Appendix~\ref{app:reproducibility}), so we place more weight on aggregate
patterns than on the exact attribution of a single forecast.

\vspace{-0.1in}

\paragraph{Scope and open questions.}
The identifiability issue extends to additive systems of the form
$f(X)+c(X,Z)$ whenever the two terms share representable $X$-dependent
directions. The measured redundancy, anchoring behaviour and forecasting
advantage of StCF are established only for the two datasets and fusion
baselines studied here. Modality competition remains a motivation rather than
a demonstrated mechanism. Training-time orthogonality reduced redundancy but
showed no clear advantage over post-hoc purification; identifiable correction
classes by construction remain an alternative, potentially at the cost of
restricting useful $X$--$Z$ interactions.
\section{Conclusion}
\label{sec:conclusion}

State-Correction Forecasting addresses an empirical asymmetry in multimodal
tropical-cyclone forecasting by preserving an explicit history-based
prediction and letting environmental context act through a gated correction.
On the two cohorts studied here, this avoids the strong short-horizon degradation of
the tested fusion baselines while retaining the benefit of context at longer
lead times. The resulting decomposition is inspectable, but we show that it
is not identified by the forecasting objective: the raw split changes by a
factor of three across anchor weights while forecast skill changes by only
about $0.1$\,hPa, and approximately one quarter to one third of the
correction energy is predictable from pressure history alone over $12$ to
$24$\,h.
An $L^2$-orthogonal convention addresses this ambiguity by fixing a unique
canonical decomposition. Its post-hoc estimate leaves every forecast
unchanged, and no tested linear or nonlinear probe recovers appreciable
residual history dependence from the purified correction, while the strongest
corrections retain their auditability pattern. Anchoring regularises the
architectural history pathway but does not itself define the canonical
attribution, and the training-time orthogonality constraint tested here
offers no clear empirical advantage over post-hoc purification.
More generally, making the components of an additive model visible is not
enough to make their contributions well defined. When such components are
interpreted as attributions, the convention that identifies them should be
made explicit and its empirical adequacy checked.

\bibliographystyle{unsrtnat}
\bibliography{references}  

\appendix

\section{Proofs}
\label{app:proofs}


\paragraph{Proof of Proposition~\ref{prop:orbit}.}
Substituting $(f+\delta,c-\delta)$ into~\eqref{eq:additive} gives
\[
  (f+\delta)+(c-\delta)=f+c=\hat y.
\]
The two pairs therefore define exactly the same predictor and, for any loss,
the same forecasting risk $R$. Their architectural components are nevertheless
different whenever $\delta\neq0$. The substitution is admissible precisely
when
\[
  f+\delta\in\Fc,
  \qquad
  c-\delta\in\Cc,
\]
which is the definition of $\mathcal S(f,c)$ in~\eqref{eq:orbit}. Hence every
$\delta\in\mathcal S(f,c)$ gives a different architectural decomposition of
the same predictor, and the forecasting objective cannot distinguish between
them. \qed

\paragraph{Proof of Proposition~\ref{prop:canonical}.}
\emph{Existence.}
Set
\[
  f^\circ=\PX m,
  \qquad
  c^\circ=m-\PX m.
\]
Then $f^\circ\in\HX$ by definition of the projection, and
\[
  \PX c^\circ
  =
  \PX m-\PX\PX m
  =
  0
\]
because $\PX$ is idempotent.

\emph{Uniqueness.}
Suppose
\[
  m=f_1+c_1=f_2+c_2,
\]
with $f_1,f_2\in\HX$ and $\PX c_1=\PX c_2=0$. Applying $\PX$ to both
decompositions and using $\PX f_i=f_i$ gives
\[
  \PX m=f_1+\PX c_1=f_1,
  \qquad
  \PX m=f_2+\PX c_2=f_2.
\]
Hence $f_1=f_2$, and therefore $c_1=c_2$.

\emph{Purification formula.}
If $m=f+c$ with $f\in\HX$, then
\[
  \PX m
  =
  f+\PX c.
\]
Thus
\[
  f^\circ=f+\PX c,
  \qquad
  c^\circ=c-\PX c.
\]

\emph{Pythagorean relation.}
Write
\[
  c=c^\circ+\PX c.
\]
Since $\PX c\in\HX$ and $\E[c^\circ\mid X]=\PX c^\circ=0$,
\[
  \E\big[c^\circ\,\PX c\big]
  =
  \E\Big[\E[c^\circ\mid X]\,\PX c\Big]
  =
  0.
\]
The two terms are therefore orthogonal in $L^2(P)$, giving
\[
  \|c\|^2
  =
  \|c^\circ\|^2+\|\PX c\|^2.
\]
\qed

\paragraph{Proof of Proposition~\ref{prop:compensation}.}
Under squared forecasting and anchor losses,
\[
  J_\lambda(f,c)
  =
  \E\big[(f+c-Y)^2\big]
  +
  \lambda\,\E\big[(f-g)^2\big].
\]

\emph{Reduction to a pointwise problem.}
Because $f$ and $g$ are functions of $X$, the tower property gives
\[
  J_\lambda(f,c)
  =
  \E\Big[
    \E\big[(f+c-Y)^2\mid X\big]
    +
    \lambda(f-g)^2
  \Big].
\]
For fixed $c$, define
\[
  a
  :=
  \E[Y-c\mid X]
  =
  \E[Y\mid X]-\PX c.
\]
Expanding the conditional squared error gives
\[
  \E\big[(f+c-Y)^2\mid X\big]
  =
  (f-a)^2
  +
  \operatorname{Var}(Y-c\mid X),
\]
where the variance term does not depend on $f$. Since the pressure pathway can
represent any function in $\HX$, minimising over $f$ reduces pointwise in $X$
to minimising
\[
  \phi(f)
  =
  (f-a)^2+\lambda(f-g)^2.
\]

\emph{First-order condition.}
The condition
\[
  \phi'(f)
  =
  2(f-a)+2\lambda(f-g)
  =
  0
\]
gives
\[
  (1+\lambda)f
  =
  a+\lambda g,
\]
and therefore
\[
  f_\lambda
  =
  \frac{\E[Y\mid X]-\PX c+\lambda g}{1+\lambda}.
\]
Subtracting $g$ and using
\[
  d_\lambda=f_\lambda-g,
  \qquad
  d_{\rm rep}=\E[Y\mid X]-g,
\]
yields
\[
  d_\lambda
  =
  \frac{d_{\rm rep}-\PX c}{1+\lambda},
\]
which is the first relation in Proposition~\ref{prop:compensation}.

\emph{Canonical pressure component.}
By Proposition~\ref{prop:canonical},
\[
  f^\circ=f+\PX c.
\]
Hence
\[
  d^\circ_\lambda
  =
  f^\circ-g
  =
  d_\lambda+\PX c
  =
  \frac{d_{\rm rep}-\PX c}{1+\lambda}+\PX c
  =
  \frac{d_{\rm rep}}{1+\lambda}
  +
  \frac{\lambda}{1+\lambda}\PX c,
\]
which is the second relation.

\emph{Joint functional objective.}
If $f$ and $c$ are independently variable, any stationary point of the joint
functional objective must in particular satisfy the first-order condition with
respect to $f$. The two relations above therefore also hold at such a
stationary point, with $c$ equal to the correction at that point. \qed

\paragraph{Fixed-reference trade-off}
\label{app:tradeoff}

\begin{proposition}[Anchor trade-off and zero-cost fixed reference]
\label{prop:tradeoff}
Let $(f_\lambda,c_\lambda)$ minimise $J_\lambda$ over
$\Fc\times\Cc$. For any loss, if $\lambda_1<\lambda_2$, then
\begin{equation}
  A(f_{\lambda_2})\le A(f_{\lambda_1}),
  \qquad
  R(f_{\lambda_2},c_{\lambda_2})
  \ge
  R(f_{\lambda_1},c_{\lambda_1}).
  \label{eq:tradeoff}
\end{equation}
Under squared loss, if
$g=\E[Y\mid X]$ and
\[
  c^\star
  :=
  \E[Y\mid X,Z]-\E[Y\mid X]
  \in\Cc,
\]
then $(g,c^\star)$ attains the Bayes risk and
$\PX c^\star=0$.
\end{proposition}

The first statement formalises the anchoring trade-off: increasing the anchor
weight keeps the pressure pathway closer to the reference $g$, but cannot
improve the optimal forecasting risk. The second shows that this trade-off
does not imply an unavoidable predictive cost for a fixed reference. If $g$
is already the optimal predictor based on the recent pressure observations
and the correction class can represent the remaining conditional-mean signal,
then fixing the pressure pathway to $g$ attains the Bayes predictor and yields
a canonical correction.

\paragraph{Proof of Proposition~\ref{prop:tradeoff}.}
\emph{(i) Monotonicity.}
Write
\[
  \theta_i=(f_{\lambda_i},c_{\lambda_i}).
\]
Since each $\theta_i$ minimises its corresponding objective,
\[
  R(\theta_1)+\lambda_1A(\theta_1)
  \le
  R(\theta_2)+\lambda_1A(\theta_2),
\]
and
\[
  R(\theta_2)+\lambda_2A(\theta_2)
  \le
  R(\theta_1)+\lambda_2A(\theta_1).
\]
Adding the two inequalities gives
\[
  (\lambda_2-\lambda_1)
  \big(A(\theta_2)-A(\theta_1)\big)
  \le0.
\]
Since $\lambda_2>\lambda_1$,
\[
  A(\theta_2)\le A(\theta_1).
\]
Substituting this into the first inequality gives
\[
  R(\theta_1)
  \le
  R(\theta_2)
  +
  \lambda_1\big(A(\theta_2)-A(\theta_1)\big)
  \le
  R(\theta_2).
\]

\emph{(ii) Zero-cost fixed reference.}
Under squared loss, the Bayes predictor is $\E[Y\mid X,Z]$. By hypothesis,
\[
  g+c^\star
  =
  \E[Y\mid X]
  +
  \big(
    \E[Y\mid X,Z]-\E[Y\mid X]
  \big)
  =
  \E[Y\mid X,Z].
\]
Thus $(g,c^\star)\in\Fc\times\Cc$ attains the Bayes risk.

Finally, by the tower property,
\[
  \PX c^\star
  =
  \E\Big[
    \E[Y\mid X,Z]-\E[Y\mid X]
    \,\Big|\, X
  \Big]
  =
  0.
\]
Hence the corresponding correction is canonical. \qed

\section{Forecasting task, model details and forecasting results}
\label{app:accuracy}

\subsection{Forecasting task and dataset construction}
\label{app:data-construction}

We consider tropical cyclones in the Western North Pacific and predict
minimum central pressure at eight lead times,
$\mathcal H=\{3,6,9,12,15,18,21,24\}$\,h, from the preceding eight
observations sampled at $3$\,h intervals.

For the Digital Typhoon dataset, we use the Western North Pacific subset and
the best-track pressure records distributed with the dataset
\citep{kitamoto2023digital}. Following \citet{kitamoto2024machine}, sequences before 1987
and sequences without sufficient temporal coverage are excluded, giving a
final period of 1987--2023 and $27{,}976$ training samples from $652$
storms, $6{,}274$ validation samples from $139$ storms and $6{,}208$ test
samples from $139$ storms.

For the ERA5-based dataset, the target pressure is the JMA \texttt{TOKYO\_PRES}
field distributed through IBTrACS \citep{knapp2010international}, covering 1980 through
August 2025. After constructing valid input--forecast windows, the cohort
contains $41{,}715$ training samples from $792$ storms, $9{,}242$ validation
samples from $169$ storms and $9{,}129$ test samples from $171$ storms.

The two datasets cover partially overlapping but non-identical sets of storms
and years. They are therefore treated as separate evaluation datasets for the
same forecasting task rather than as two measurements of one test set; all
comparisons are made within a cohort against its own history-only baseline.
Train, validation and test partitions are constructed by storm identity,
generated once with seed $42$ and held fixed across all architectures and
training seeds.

\subsection{State representations}
\label{app:representations}

\paragraph{Digital Typhoon.}
Satellite images are embedded with a reproduction of the ResNet-34 MoCo~v2
representation-learning pipeline introduced with the Digital Typhoon
benchmark \citep{kitamoto2024machine,he2020momentum}, giving
$z^{\mathrm{DT}}_t\in\R^{512}$. The image encoder is frozen during
forecasting-model training, so all compared architectures receive the same
fixed satellite representation.

\paragraph{ERA5.}
We use atmospheric temperature centred on the cyclone's eye as the state.
The choice is physically motivated: central pressure is linked to the
storm's vertical thermodynamic structure, tropical cyclones being warm-core
systems whose intensity evolution is associated with the development and
maintenance of a vertically coherent thermal anomaly. Multi-level
temperature fields therefore provide a compact description of the storm's
vertical thermodynamic state. For each storm time step the state is a
cyclone-centred temperature field of size $96\times96$ at seven pressure
levels ($200$, $250$, $300$, $500$, $700$, $850$, $925$\,hPa), constructed by
cross-referencing IBTrACS best-track coordinates with the ERA5 grid
\citep{hersbach2023era5} and extracting a window centred on the storm position.
The fields are encoded with a SiamMAE ViT-S \citep{gupta2023siamese,dosovitskiy2020image}
(patch size $8$, embedding dimension $384$, $12$ transformer layers, $6$
attention heads), pretrained on these fields with an $80\%$
masked-reconstruction objective, the checkpoint with the best validation
reconstruction being retained; we use its average-pooled patch
representation, $z^{\mathrm{ERA5}}_t\in\R^{384}$. The encoder remains frozen
during all forecasting experiments.

\subsection{Architecture, models compared and training}
\label{app:model}

\paragraph{Architecture.}
The pressure pathway of~\eqref{eq:stcf} is a transformer encoder
\citep{vaswani2017attention} over the eight most recent pressure observations,
decoded per horizon with learned horizon queries into $\Delta y_{t,h}$; it
is never gated. The state pathway encodes the sequence of state
representations with the same architecture and decodes $\Delta z_{t,h}$ with
the same horizon queries. The gate $\beta_{t,h}\in(0,1)$ is a sigmoid head
reading both pathways' encoded context, learned jointly and initialised near
zero, so that the state pathway starts with no influence. State information
never enters the pressure pathway; pressure information enters the
correction through the gate. Dropout is applied at $13$ sites, all with
$p=0.2$: nine \texttt{nn.Dropout} modules (the two pressure-encoder layers
and the pressure, correction and gate heads) and four attention-weight
dropouts inside the multi-head attention modules.

\paragraph{Models compared.}
All learned models predict each horizon as a residual over the last
observation, $\hat y_{t+h}=y_t+\Delta y_{t,h}$, and differ only in how
$\Delta y_{t,h}$ is computed. Citations for the two fusion baselines refer to
the fusion mechanisms they instantiate, not to the cited architectures as a
whole.
\begin{itemize}
\item \emph{Persistence}: $\hat y_{t+h}=y_t$, a deterministic baseline with
  no parameters or seed dependence.
\item \emph{Pressure history}: a state-blind model trained from the recent
  pressure history alone; the same architecture serves as the anchor $g$.
\item \emph{Early concatenation}: pressure and state tokens are concatenated
  into one sequence \citep{baltruvsaitis2018multimodal} and processed jointly by a
  shared transformer encoder before decoding.
\item \emph{Cross-attention}: pressure-history and state representations are
  fused through cross-attention \citep{tsai2019multimodal}.
\item \emph{Ungated additive}: the state-derived correction is added
  unconditionally, without a gate.
\item \emph{Fixed reference}: the pressure pathway and the shared horizon
  queries are frozen at the anchor; the state pathway, the gate and a
  trainable copy of the horizon queries ($1{,}024$ parameters) can move the
  forecast away from the reference.
\item \emph{StCF} (soft-anchored): the pressure pathway remains trainable
  but is regularised toward the frozen anchor with $\lambda_A=0.3$.
\item \emph{Shuffled state}: StCF in which each sample's state sequence is
  swapped with another's via a permutation fixed once per split, breaking
  the correspondence between state and target storm.
\end{itemize}

\paragraph{Training and model selection.}
A separate pressure-history anchor is trained per cohort with seed $42$,
frozen and reused by all anchored runs. All models minimise, at each
horizon, the forecasting term $\mathrm{SmoothL1}(\hat y_{t+h},y_{t+h})$,
summed over $h\in\mathcal H$; the pressure-history, early-concatenation and
cross-attention models are trained on this term alone, and the ungated,
soft-anchored and shuffled-state variants add the stop-gradient term
of~\eqref{eq:anchor}. The reference value $\lambda_A=0.3$ was selected
using validation performance and training stability on ERA5, and then fixed
without further tuning for Digital Typhoon.
The fixed reference freezes the pressure pathway outright, so no
regularisation term is needed. Optimisation uses a learning rate of
$10^{-3}$ with a five-epoch warm-up and a plateau scheduler, early stopping
on validation MAE with patience $15$ and at most $100$ epochs. All models are
trained with seeds $\{42,1,2,3\}$; for each seed, model selection is based
exclusively on validation performance, and the checkpoint with the lowest
validation error is evaluated once on the test set.

\paragraph{Evaluation.}
We report the mean absolute error in hPa at each horizon; the aggregate
metric is the unweighted average of the eight horizon-specific MAEs,
$\mathrm{MAE}_{\mathrm{avg}}=\tfrac{1}{|\mathcal H|}\sum_{h\in\mathcal H}\mathrm{MAE}_h$,
averaged over the four training seeds.

\subsection{Aggregate paired comparisons}
\label{app:aggregate-bootstrap}

Tables~\ref{tab:agg-dt} and~\ref{tab:agg-era5} report the across-horizon
paired comparisons underlying the significance markers of
Table~\ref{tab:accuracy}, with the storm-clustered bootstrap of
Appendix~\ref{app:bootstrap}. StCF is a significant improvement over every
comparator on Digital Typhoon, and over every comparator except early
concatenation on ERA5 ($p\simeq0.12$).

\begin{table}[H]
\centering
\small
\caption{Digital Typhoon, paired storm-clustered comparisons. Improvements
are reductions in aggregate MAE obtained by StCF relative to each comparison
model (hPa; positive favours StCF).}
\label{tab:agg-dt}
\begin{tabular}{l r l l}
\toprule
Comparison model & StCF improvement & $95\%$ CI & $p$\\
\midrule
Pressure history      & $0.607$ & $[0.489,0.732]$ & $<10^{-3}$\\
Early concatenation   & $0.217$ & $[0.130,0.312]$ & $<10^{-3}$\\
Cross-attention       & $0.124$ & $[0.051,0.195]$ & $<10^{-3}$\\
Ungated additive      & $0.123$ & $[0.078,0.167]$ & $<10^{-3}$\\
Fixed reference       & $0.128$ & $[0.080,0.173]$ & $<10^{-3}$\\
Shuffled state        & $0.603$ & $[0.484,0.726]$ & $<10^{-3}$\\
\bottomrule
\end{tabular}
\end{table}

\begin{table}[H]
\centering
\small
\caption{ERA5, paired storm-clustered comparisons. Same conventions as
Table~\ref{tab:agg-dt}.}
\label{tab:agg-era5}
\begin{tabular}{l r l l}
\toprule
Comparison model & StCF improvement & $95\%$ CI & $p$\\
\midrule
Pressure history      & $0.614$ & $[0.523,0.707]$ & $<10^{-3}$\\
Early concatenation   & $0.053$ & $[-0.013,0.124]$ & $0.120$\\
Cross-attention       & $0.094$ & $[0.033,0.164]$ & $0.002$\\
Ungated additive      & $0.199$ & $[0.147,0.252]$ & $<10^{-3}$\\
Fixed reference       & $0.208$ & $[0.164,0.252]$ & $<10^{-3}$\\
Shuffled state        & $0.606$ & $[0.510,0.704]$ & $<10^{-3}$\\
\bottomrule
\end{tabular}
\end{table}

\subsection{Per-horizon results}
\label{app:horizons}

Tables~\ref{tab:horizon-dt} and~\ref{tab:horizon-era5} give the full
per-horizon test MAE for all models and persistence; both fusion variants
are reported on both datasets. Tables~\ref{tab:paired-dt}
and~\ref{tab:paired-era5} give paired comparisons at individual horizons,
restricted to the short-lead regime where the pressure history is most
predictive: StCF comparisons run to $12$\,h to show that the advantage
persists, and fusion-versus-history comparisons are shown at $3$ and $6$\,h,
where the degradation occurs.

Both fusion baselines are significantly less accurate than the history-only
model at $3$\,h on both datasets (Digital Typhoon: $-0.470$ and $-0.433$\,hPa;
ERA5: $-0.105$ and $-0.214$\,hPa; all $p<10^{-3}$). On Digital Typhoon the
deficit persists at $6$\,h for both ($-0.237$ and $-0.106$\,hPa, $p<10^{-3}$);
on ERA5 it closes by $6$\,h, but the apparent reversal is not significant
for either baseline ($+0.026$\,hPa, $p=0.16$ and $0.18$). StCF avoids this
failure: at $3$\,h it is $0.041$\,hPa worse than the history-only model on
Digital Typhoon and statistically indistinguishable from it on ERA5
($p=0.27$), against deficits of $0.43$--$0.47$\,hPa for the fusion baselines
on Digital Typhoon. Its advantage over the history-only model then grows,
reaching $+0.416$ (Digital Typhoon) and $+0.423$\,hPa (ERA5) at $12$\,h.
Against both fusion baselines, StCF's advantage is largest at the shortest
horizon and narrows with lead time, but remains significant throughout,
down to $p=0.041$ at $12$\,h.

\begin{table}[H]
\centering
\small
\caption{Per-horizon test MAE, Digital Typhoon (hPa). Global MAE is mean
$\pm$ std over four seeds; per-horizon values are seed means. Persistence is
deterministic.}
\label{tab:horizon-dt}
\begin{tabular}{l c cccccccc}
\toprule
Model & Global & +3h & +6h & +9h & +12h & +15h & +18h & +21h & +24h\\
\midrule
Persistence & $6.64$ & 1.53 & 3.03 & 4.54 & 6.00 & 7.46 & 8.85 & 10.21 & 11.49\\
Pressure history & $4.70\pm0.01$ & 1.01 & 2.12 & 3.19 & 4.19 & 5.23 & 6.27 & 7.29 & 8.28\\
Early concatenation & $4.31\pm0.04$ & 1.48 & 2.35 & 3.21 & 3.99 & 4.76 & 5.51 & 6.23 & 6.92\\
Cross-attention & $4.21\pm0.10$ & 1.44 & 2.22 & 3.07 & 3.86 & 4.66 & 5.42 & 6.16 & 6.87\\
Ungated additive & $4.21\pm0.06$ & 1.30 & 2.19 & 3.05 & 3.84 & 4.66 & 5.45 & 6.23 & 6.98\\
Fixed reference & $4.22\pm0.04$ & 1.07 & 2.05 & 3.01 & 3.86 & 4.72 & 5.54 & 6.36 & 7.12\\
Shuffled state & $4.69\pm0.01$ & 0.99 & 2.12 & 3.19 & 4.19 & 5.23 & 6.27 & 7.28 & 8.26\\
StCF & $4.09\pm0.03$ & 1.05 & 2.02 & 2.95 & 3.77 & 4.59 & 5.37 & 6.12 & 6.83\\
\bottomrule
\end{tabular}
\end{table}

\begin{table}[H]
\centering
\small
\caption{Per-horizon test MAE, ERA5 (hPa). Same conventions as
Table~\ref{tab:horizon-dt}.}
\label{tab:horizon-era5}
\begin{tabular}{l c cccccccc}
\toprule
Model & Global & +3h & +6h & +9h & +12h & +15h & +18h & +21h & +24h\\
\midrule
Persistence & $5.85$ & 1.39 & 2.74 & 4.07 & 5.33 & 6.59 & 7.76 & 8.91 & 9.99\\
Pressure history & $4.29\pm0.01$ & 1.05 & 2.02 & 3.01 & 3.87 & 4.78 & 5.66 & 6.53 & 7.36\\
Early concatenation & $3.72\pm0.02$ & 1.16 & 1.99 & 2.81 & 3.51 & 4.20 & 4.82 & 5.39 & 5.91\\
Cross-attention & $3.77\pm0.05$ & 1.27 & 1.99 & 2.81 & 3.50 & 4.21 & 4.85 & 5.47 & 6.02\\
Ungated additive & $3.87\pm0.03$ & 1.15 & 2.00 & 2.86 & 3.58 & 4.34 & 5.03 & 5.71 & 6.31\\
Fixed reference & $3.88\pm0.03$ & 1.04 & 1.97 & 2.87 & 3.60 & 4.36 & 5.06 & 5.75 & 6.38\\
Shuffled state & $4.28\pm0.01$ & 1.03 & 2.01 & 2.99 & 3.86 & 4.78 & 5.66 & 6.53 & 7.35\\
StCF & $3.67\pm0.03$ & 1.05 & 1.92 & 2.76 & 3.44 & 4.14 & 4.77 & 5.37 & 5.91\\
\bottomrule
\end{tabular}
\end{table}

\begin{table}[H]
\centering
\small
\caption{Digital Typhoon, paired storm-clustered comparisons by horizon.
Improvement is the MAE reduction of the first model over the second (hPa;
positive favours the first).}
\label{tab:paired-dt}
\begin{tabular}{l l r l l}
\toprule
Comparison & Horizon & Improvement & $95\%$ CI & $p$\\
\midrule
StCF vs pressure history & +3h & $-0.041$ & $[-0.058,-0.024]$ & $<10^{-3}$\\
StCF vs pressure history & +6h & $+0.093$ & $[+0.062,+0.126]$ & $<10^{-3}$\\
StCF vs pressure history & +9h & $+0.234$ & $[+0.180,+0.292]$ & $<10^{-3}$\\
StCF vs pressure history & +12h & $+0.416$ & $[+0.328,+0.509]$ & $<10^{-3}$\\
StCF vs early concatenation & +3h & $+0.429$ & $[+0.383,+0.479]$ & $<10^{-3}$\\
StCF vs early concatenation & +6h & $+0.330$ & $[+0.272,+0.392]$ & $<10^{-3}$\\
StCF vs early concatenation & +9h & $+0.254$ & $[+0.177,+0.333]$ & $<10^{-3}$\\
StCF vs early concatenation & +12h & $+0.222$ & $[+0.125,+0.323]$ & $<10^{-3}$\\
StCF vs cross-attention & +3h & $+0.392$ & $[+0.354,+0.432]$ & $<10^{-3}$\\
StCF vs cross-attention & +6h & $+0.199$ & $[+0.156,+0.242]$ & $<10^{-3}$\\
StCF vs cross-attention & +9h & $+0.120$ & $[+0.062,+0.178]$ & $<10^{-3}$\\
StCF vs cross-attention & +12h & $+0.089$ & $[+0.016,+0.162]$ & $0.018$\\
Early concatenation vs pressure history & +3h & $-0.470$ & $[-0.525,-0.419]$ & $<10^{-3}$\\
Early concatenation vs pressure history & +6h & $-0.237$ & $[-0.308,-0.171]$ & $<10^{-3}$\\
Cross-attention vs pressure history & +3h & $-0.433$ & $[-0.479,-0.390]$ & $<10^{-3}$\\
Cross-attention vs pressure history & +6h & $-0.106$ & $[-0.160,-0.051]$ & $<10^{-3}$\\
\bottomrule
\end{tabular}
\end{table}

\begin{table}[H]
\centering
\small
\caption{ERA5, paired storm-clustered comparisons by horizon. Same
conventions as Table~\ref{tab:paired-dt}.}
\label{tab:paired-era5}
\begin{tabular}{l l r l l}
\toprule
Comparison & Horizon & Improvement & $95\%$ CI & $p$\\
\midrule
StCF vs pressure history & +3h & $+0.008$ & $[-0.006,+0.021]$ & $0.272$\\
StCF vs pressure history & +6h & $+0.098$ & $[+0.072,+0.123]$ & $<10^{-3}$\\
StCF vs pressure history & +9h & $+0.248$ & $[+0.207,+0.289]$ & $<10^{-3}$\\
StCF vs pressure history & +12h & $+0.423$ & $[+0.358,+0.489]$ & $<10^{-3}$\\
StCF vs early concatenation & +3h & $+0.112$ & $[+0.096,+0.130]$ & $<10^{-3}$\\
StCF vs early concatenation & +6h & $+0.072$ & $[+0.047,+0.098]$ & $<10^{-3}$\\
StCF vs early concatenation & +9h & $+0.050$ & $[+0.010,+0.094]$ & $0.015$\\
StCF vs early concatenation & +12h & $+0.061$ & $[+0.002,+0.128]$ & $0.041$\\
StCF vs cross-attention & +3h & $+0.222$ & $[+0.197,+0.251]$ & $<10^{-3}$\\
StCF vs cross-attention & +6h & $+0.072$ & $[+0.049,+0.100]$ & $<10^{-3}$\\
StCF vs cross-attention & +9h & $+0.051$ & $[+0.015,+0.095]$ & $0.002$\\
StCF vs cross-attention & +12h & $+0.061$ & $[+0.007,+0.125]$ & $0.023$\\
Early concatenation vs pressure history & +3h & $-0.105$ & $[-0.126,-0.086]$ & $<10^{-3}$\\
Early concatenation vs pressure history & +6h & $+0.026$ & $[-0.011,+0.061]$ & $0.163$\\
Cross-attention vs pressure history & +3h & $-0.214$ & $[-0.247,-0.186]$ & $<10^{-3}$\\
Cross-attention vs pressure history & +6h & $+0.026$ & $[-0.014,+0.061]$ & $0.181$\\
\bottomrule
\end{tabular}
\end{table}

\subsection{Model sizes}
\label{app:sizes}

Table~\ref{tab:sizes} reports trainable parameter counts for the forecasting
models. 

\begin{table}[H]
\centering
\small
\caption{Trainable parameter counts. StCF uses fewer parameters than either
fusion baseline.}
\label{tab:sizes}
\begin{tabular}{l cc}
\toprule
Model & Digital Typhoon & ERA5\\
\midrule
Pressure history      & 481{,}025 & 481{,}025\\
Early concatenation   & 746{,}241 & 729{,}601\\
Cross-attention       & 878{,}593 & 861{,}953\\
Shuffled state        & 664{,}195 & 647{,}555\\
StCF                  & 664{,}195 & 647{,}555\\
\bottomrule
\end{tabular}
\end{table}

\subsection{Skill by lead time}
\label{app:skill}

\begin{figure}[H]
\centering
\includegraphics[width=0.7\textwidth]{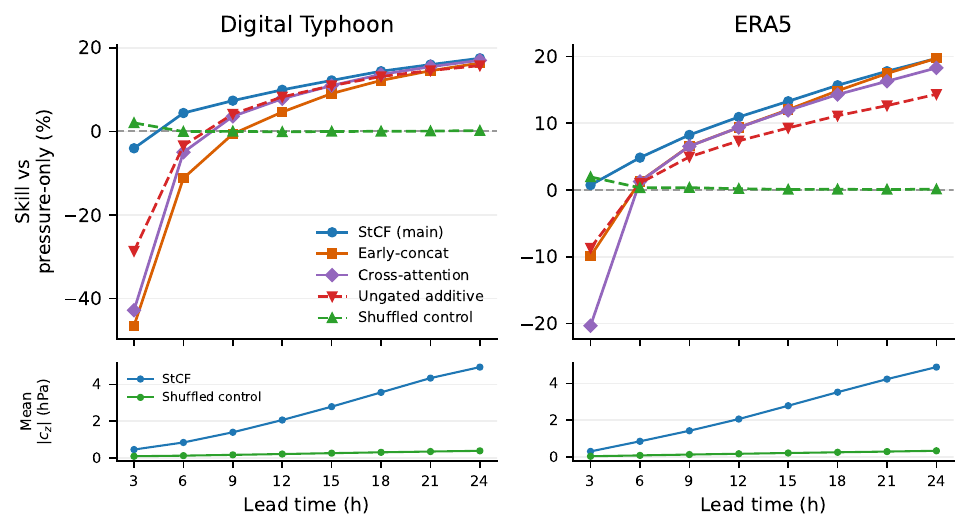}
\caption{Skill relative to the history-only model by lead time (top) and
mean $|c|$ for StCF and its shuffled-state control (bottom). The fusion
baselines lose to the history-only model at short lead times before catching
up; StCF stays close to it early and gains steadily thereafter.}
\label{fig:skill}
\end{figure}

\subsection{Auditability of the raw correction: shuffled control and within-horizon contrasts}
\label{app:raw-audit}

The raw-correction columns of Table~\ref{tab:auditability} rank corrections
by magnitude pooled over horizons. Two checks show that the pattern they
display, larger corrections being more often aligned and more
error-reducing, is neither an artefact of the architecture nor a pure effect
of lead time. Table~\ref{tab:audit-shuffled} adds the shuffled-state
control: under shuffling, alignment stays near chance ($48$--$54\%$) and the
mean error reduction stays at or below zero in every magnitude group, on
both datasets. Tables~\ref{tab:contrast-dt} and~\ref{tab:contrast-era5} rank
corrections into quintiles separately within each seed and horizon and
contrast the largest and smallest quintiles at each horizon, reporting
$\Delta_{\mathrm{align}}=\mathrm{Alignment}_{Q5}-\mathrm{Alignment}_{Q1}$ in
percentage points and $\Delta_{\mathrm{error}}=\Delta E_{Q5}-\Delta E_{Q1}$
in hPa. For informative states the alignment contrast grows with lead time
on both datasets, reaching $32.5$ (Digital Typhoon) and $33.9$ (ERA5) points
at $24$\,h; the error-reduction contrast starts near zero at $3$\,h, where
the pressure history is already highly predictive, and grows from $6$\,h
onward to $5.43$ and $6.24$\,hPa. Under shuffled states both contrasts remain
close to zero. These results are on the raw correction $c$; Section~\ref{sec:res-purification}
recomputes the pooled statistics on the canonical correction.

\begin{table}[H]
\centering
\small
\caption{Auditability of the raw correction, informative versus
shuffled-state control (test, mean $\pm$ std over four seeds; corrections
ranked by $|c|$ within each seed; $|c|$ and $\Delta E$ in hPa).}
\label{tab:audit-shuffled}
\begin{tabular}{l l l ccc}
\toprule
Cohort & Condition & Corrections & Mean $|c|$ & Alignment & Mean $\Delta E$\\
\midrule
Digital Typhoon & informative & all     & $2.55\pm0.11$ & $67.5\pm0.3\%$ & $0.79\pm0.01$\\
                &             & top 10\% & $10.30\pm0.32$ & $85.7\pm1.8\%$ & $4.29\pm0.19$\\
                &             & top 1\%  & $18.49\pm1.03$ & $91.6\pm2.3\%$ & $10.39\pm0.34$\\
Digital Typhoon & shuffled    & all     & $0.24\pm0.19$ & $51.9\pm1.8\%$ & $-0.00\pm0.01$\\
                &             & top 10\% & $0.70\pm0.81$ & $50.1\pm4.0\%$ & $-0.03\pm0.05$\\
                &             & top 1\%  & $1.07\pm1.41$ & $54.3\pm4.9\%$ & $-0.00\pm0.06$\\
\midrule
ERA5 & informative & all     & $2.51\pm0.09$ & $66.5\pm2.0\%$ & $0.78\pm0.09$\\
     &             & top 10\% & $11.83\pm0.69$ & $86.7\pm1.6\%$ & $4.82\pm0.48$\\
     &             & top 1\%  & $25.35\pm1.77$ & $96.0\pm2.3\%$ & $12.54\pm0.87$\\
ERA5 & shuffled    & all     & $0.20\pm0.15$ & $50.2\pm1.0\%$ & $-0.01\pm0.00$\\
     &             & top 10\% & $1.02\pm1.22$ & $49.2\pm4.1\%$ & $-0.06\pm0.07$\\
     &             & top 1\%  & $2.07\pm2.90$ & $48.4\pm5.8\%$ & $-0.26\pm0.45$\\
\bottomrule
\end{tabular}
\end{table}

\begin{table}[H]
\centering
\small
\caption{Within-horizon contrast between large and small raw corrections,
Digital Typhoon (largest minus smallest quintile; mean $\pm$ std over four
seeds).}
\label{tab:contrast-dt}
\begin{tabular}{l cc cc}
\toprule
 & \multicolumn{2}{c}{Informative} & \multicolumn{2}{c}{Shuffled}\\
\cmidrule{2-3}\cmidrule{4-5}
Horizon & $\Delta_{\mathrm{align}}$ (pp) & $\Delta_{\mathrm{error}}$ (hPa) & $\Delta_{\mathrm{align}}$ (pp) & $\Delta_{\mathrm{error}}$ (hPa)\\
\midrule
+3h  & $14.1\pm3.7$ & $-0.12\pm0.11$ & $-0.5\pm2.4$ & $-0.00\pm0.02$\\
+6h  & $22.2\pm2.9$ & $0.48\pm0.11$  & $5.7\pm2.8$  & $0.01\pm0.01$\\
+9h  & $26.1\pm2.2$ & $1.05\pm0.10$  & $1.8\pm1.4$  & $-0.00\pm0.02$\\
+12h & $26.9\pm0.9$ & $1.80\pm0.15$  & $1.3\pm1.6$  & $-0.01\pm0.02$\\
+15h & $28.8\pm1.6$ & $2.68\pm0.15$  & $0.6\pm1.7$  & $-0.01\pm0.02$\\
+18h & $31.5\pm2.3$ & $3.65\pm0.14$  & $0.5\pm1.0$  & $-0.02\pm0.03$\\
+21h & $32.8\pm2.8$ & $4.54\pm0.21$  & $-1.2\pm0.7$ & $-0.04\pm0.04$\\
+24h & $32.5\pm2.4$ & $5.43\pm0.17$  & $-1.7\pm1.8$ & $-0.05\pm0.07$\\
\bottomrule
\end{tabular}
\end{table}

\begin{table}[H]
\centering
\small
\caption{Within-horizon contrast between large and small raw corrections,
ERA5. Same conventions as Table~\ref{tab:contrast-dt}.}
\label{tab:contrast-era5}
\begin{tabular}{l cc cc}
\toprule
 & \multicolumn{2}{c}{Informative} & \multicolumn{2}{c}{Shuffled}\\
\cmidrule{2-3}\cmidrule{4-5}
Horizon & $\Delta_{\mathrm{align}}$ (pp) & $\Delta_{\mathrm{error}}$ (hPa) & $\Delta_{\mathrm{align}}$ (pp) & $\Delta_{\mathrm{error}}$ (hPa)\\
\midrule
+3h  & $13.1\pm3.9$ & $0.01\pm0.08$ & $0.1\pm5.3$  & $-0.01\pm0.01$\\
+6h  & $23.9\pm1.3$ & $0.64\pm0.14$ & $4.1\pm2.4$  & $-0.00\pm0.01$\\
+9h  & $27.5\pm0.6$ & $1.27\pm0.19$ & $2.7\pm3.8$  & $-0.01\pm0.02$\\
+12h & $28.4\pm2.3$ & $2.02\pm0.31$ & $1.1\pm4.3$  & $-0.03\pm0.04$\\
+15h & $30.7\pm2.5$ & $2.92\pm0.35$ & $-0.2\pm5.1$ & $-0.04\pm0.04$\\
+18h & $31.7\pm2.1$ & $3.95\pm0.38$ & $-0.5\pm6.0$ & $-0.04\pm0.02$\\
+21h & $32.5\pm2.4$ & $5.04\pm0.48$ & $-1.9\pm6.1$ & $-0.05\pm0.05$\\
+24h & $33.9\pm3.1$ & $6.24\pm0.55$ & $-2.1\pm4.9$ & $-0.06\pm0.07$\\
\bottomrule
\end{tabular}
\end{table}

\section{Experimental setup and estimators}
\label{app:data}



\subsection{History probes}
\label{app:probes}

The primary estimate
\[
  \hat q_h(X)\approx\E[c_h\mid X]
\]
is a ridge regression fitted separately for every model, seed and horizon.
Its feature vector is
\[
  \varphi_h(X)
  =
  \big[
    x_{\rm std},
    \ \mathrm{anchor\_pooled},
    \ \mathrm{anchor\_ctx}_h,
    \ g_h(X),
    \ y_t,
    \ \mathrm{RFF}(x_{\rm std})
  \big],
\]
with block dimensions
\[
  8 + 128 + 128 + 1 + 1 + 256 = 522.
\]
Here $x_{\rm std}$ denotes the standardised eight-value pressure history,
$\mathrm{anchor\_pooled}$ the frozen anchor's pooled representation,
$\mathrm{anchor\_ctx}_h$ its horizon-specific decoded representation,
$g_h(X)$ the anchor forecast, $y_t$ the current pressure, and
$\mathrm{RFF}(x_{\rm std})$ $256$ random Fourier features using a
median-distance bandwidth.

The cached feature representation contains an additional constant column
($523$ columns in total), but the ridge probe drops this column. The probe
standardises its $522$ input features using training-set statistics and
centres the training target; its closed-form ridge solution therefore has an
unpenalised intercept. The ridge penalty is selected on validation storms
from a logarithmic grid and the selected probe is then applied to test
storms.

Three nonlinear probes test whether the conclusions depend on the linear
feature class. A $2\times64$ MLP and a $2\times256$ MLP take the standardised
history together with $y_t$ ($9$ inputs) and use validation-based early
stopping. An RBF kernel ridge uses the standardised eight-value history with
centred targets and a training subsample of at most $8{,}000$ samples. All
probes obey the same train/validation/test separation: parameters are fitted
on training storms, model or hyperparameter selection uses validation storms
only, and test predictions are produced only after selection.

\subsection{Purification diagnostics}
\label{app:purification-details}

Given the selected primary probe, we form
\[
  \hat c^\circ=c-\hat q,
  \qquad
  \hat f^\circ=f+\hat q ,
\]
so that
\[
  \hat f^\circ+\hat c^\circ=f+c=\yhat
\]
exactly for every sample.

We report
\[
R_h=\frac{\|\hat q_h\|_2^2}{\|c_h\|_2^2}
\]
as the fraction of correction energy predictable from pressure history, together
with
\[
\mathrm{RMS}(\hat q_h)=\sqrt{\E[\hat q_h^2]}
\]
in hPa, which gives the corresponding absolute magnitude. The absolute scale
is particularly informative at the shortest horizons, where the correction
itself is small and $R_h$ shows greater seed-to-seed variability. We also
report the residual of the Pythagorean relation in equation~\ref{eq:pythagoras}.

Importantly, residual history dependence is not evaluated by reusing the
probe that produced $\hat q$. For each probe family, a \emph{new} probe is
fitted on training storms with $\hat c^\circ$ as its target, selected on
validation storms and evaluated on test storms. We report
$R^2(X\to\hat c^\circ)$ from these probes. Thus the empirical claim is not
that $\hat c^\circ$ is exactly independent of all functions of $X$, but that
no tested probe recovers appreciable residual history dependence.

\subsection{Repair-term proxy and compensation regression}
\label{app:compensation-details}

The repair term
\[
  d_{\rm rep}=\E[Y\mid X]-g
\]
involves the true conditional
expectation $\E[Y\mid X]$ and is not directly observed. We estimate it from the shuffled-state control,
trained with anchor weight $\lambda_{\rm sh}=0.3$. From
Proposition~\ref{prop:compensation}, its drift $d_{\rm sh}$ and estimated
history-predictable correction $\hat q_{\rm sh}$ give
\[
  \hat d_{\rm rep}
  =
  (1+\lambda_{\rm sh})d_{\rm sh}
  +\hat q_{\rm sh}.
\]
The proxy is computed for each shuffled seed, aligned per sample, and averaged
over the four seeds. Because $d_{\rm rep}$ does not depend on the anchor
weight of the model under test, the same proxy is used throughout the anchor
sweep.

For each model, seed and horizon we fit
\[
  d
  =
  a
  +
  b_{\rm rep}\hat d_{\rm rep}
  +
  b_q\hat q
  +
  \varepsilon .
\]
Under the idealised functional analysis of
Proposition~\ref{prop:compensation},
\[
  b_{\rm rep}=\frac{1}{1+\lambda_A},
  \qquad
  b_q=-\frac{1}{1+\lambda_A}.
\]
Our primary quantity of interest is $b_q$, which measures how strongly the
history pathway compensates the history-predictable component carried by the
correction. The repair proxy is included as a nuisance regressor so that this
compensation is not conflated with improvement of the history pathway over
the reference $g$. Because $\hat d_{\rm rep}$ is itself estimated, we
interpret $b_q$ conditionally on this joint regression specification; the
corresponding repair-proxy check is reported in
Appendix~\ref{app:sweep-full}.

\subsection{Empirical attribution reference scales}
\label{app:floor}

We use two empirical quantities to calibrate the scale of attribution
differences. First, independently trained history-only models with seeds
$1$, $2$ and $3$ are compared with the seed-42 anchor; their drift provides
a reference scale for how close independently trained history predictors can
remain to the same reference. Second, pairwise per-sample disagreement among
history-only seeds provides a reference scale for the resolution of
per-sample attribution. These quantities are empirical calibration scales,
not theoretical lower bounds.

\subsection{Uncertainty and bootstrap}
\label{app:bootstrap}

For attribution quantities the primary uncertainty is variation across the
four independently trained seeds, reported as mean $\pm$ standard deviation.
For paired model comparisons, naive sample-level tests are inappropriate
because forecast windows from the same storm overlap and have correlated
errors. We therefore use a paired storm-clustered bootstrap
\citep{field2007bootstrapping}, resampling entire storms with replacement and retaining
all samples belonging to each selected storm, which preserves within-storm
dependence while treating storms as independent sampling units and imposes
no parametric form on the error distribution. For each test sample $i$ (a
storm, time step and horizon) and model $m$, the seed-averaged absolute
error is $e_m(i)=\frac1S\sum_{s=1}^{S}|\hat y^{(s)}_m(i)-y(i)|$ with $S=4$.
To compare models A and B we report the point estimate
$d=\mathrm{MAE}_{\mathrm A}-\mathrm{MAE}_{\mathrm B}$, computed once on the
full test set (for readability, the improvement $-d$, so that positive
values favour the first-listed model), and its uncertainty from $R$
bootstrap replicates, each resampling the test storms with replacement
($139$ for Digital Typhoon, $171$ for ERA5), keeping every sample of a drawn
storm and recomputing the difference $d^{(b)}$. From $\{d^{(b)}\}$ we report
the $95\%$ percentile interval and a two-sided percentile significance value
\citep{rousselet2021percentile},
\[
  p_{\mathrm{boot}}
  =\min\!\Big(1,\;2\min\Big[\tfrac1R\textstyle\sum_b\mathbbm 1[d^{(b)}\le0],\;
  \tfrac1R\textstyle\sum_b\mathbbm 1[d^{(b)}\ge0]\Big]\Big),
\]
which corresponds to inversion of the equal-tailed percentile interval
rather than to a null-centred resampling test. The forecasting comparisons
use $R=10{,}000$; the attribution comparisons use $R=2{,}000$.

The bootstrap resamples storms but not training seeds. It therefore measures
storm-sampling uncertainty conditional on the trained models and can
understate uncertainty for quantities dominated by seed-to-seed variation.
Where the two sources give different impressions, we treat the seed
variation as primary.

\subsection{Training loss and evaluation metric}
\label{app:loss}

StCF is trained with SmoothL1 losses in normalised units. The transition from
the quadratic to the linear regime corresponds to approximately $24$\,hPa in
physical units. Approximately $99\%$ of forecast residuals and all anchor
residuals lie below this transition, so the objective is quadratic over the
bulk of the observed residual distribution. This is the sense in which the
squared-loss analysis of Section~\ref{sec:theory} approximates the implemented
training objective.

The evaluation metric is MAE in hPa, reported separately by lead time and as
 the unweighted average across the eight horizons.

\section{Additional results on the reference models: anchor sweep, redundancy and purification}
\label{app:phase0}

\subsection{Full anchor sweep and compensation diagnostics}
\label{app:sweep-full}

For clarity, Table~\ref{tab:sweep} reports the quantities used throughout the
anchor analysis. The raw drift
\[
d=f-g
\]
measures how far the architectural history pathway moves from the independent
history-only reference $g$, while
\[
\hat d^\circ=\hat f^\circ-g
\]
is the corresponding drift after purification. The quantity
$\hat q\approx\E[c\mid X]$ estimates the part of the correction predictable
from pressure history alone, and $\mathrm{RMS}\,\hat q$ measures its typical
magnitude. Finally, $b_q$ is the coefficient of $\hat q$ in the joint
regression
\[
d=a+b_{\mathrm{rep}}\hat d_{\mathrm{rep}}+b_q\hat q+\varepsilon,
\]
with idealised value $-1/(1+\lambda_A)$ under
Proposition~\ref{prop:compensation}.

The sweep shows that increasing $\lambda_A$ strongly reduces the raw drift
and the history-predictable part of the correction while forecast MAE changes
comparatively little. The compensation coefficient $b_q$ follows the
predicted pattern: it is approximately $-1$ without anchoring and decreases
systematically in magnitude as anchoring strengthens. In contrast, the
canonical drift $\mathrm{mean}|\hat d^\circ|$ is smallest at intermediate
anchor weights and rises again toward the fixed-reference model, illustrating
that anchoring controls the architectural pathway $f$ but does not itself
force the canonical history component $\hat f^\circ$ toward $g$.

The repair proxy $\hat d_{\mathrm{rep}}$ is included only as a nuisance
regressor to separate repair from compensation when estimating $b_q$.
Because the proxy is noisy, we do not interpret its coefficient as a primary
result. The two regressors are not strongly collinear (their absolute correlation remains below approximately $0.66$), so the joint regression can separate the repair and compensation terms. $b_q$ is
therefore the compensation diagnostic reported throughout.

\begin{table}[H]
\centering
\small
\caption{Anchor-weight sweep on the reference StCF architecture (test; four
seeds). MAE is the seed mean over all horizons; attribution quantities are
mean $\pm$ std over seeds at $h\ge12$\,h. The compensation coefficient
$b_q$ is NA for the fixed reference, where $d\equiv0$. The history-only
reference scale is the seed-to-seed drift of independently trained
history-only models (Appendix~\ref{app:floor}).}
\label{tab:sweep}

\textbf{ERA5}

\vspace{2pt}
\begin{tabular}{c c c c c c}
\toprule
$\lambda_A$
& MAE
& $\mathrm{mean}|d|$
& $\mathrm{mean}|\hat d^\circ|$
& $\mathrm{RMS}\,\hat q$
& $b_q$ \\
& (hPa) & (hPa) & (hPa) & (hPa) & \\
\midrule
$0$   & $3.718$ & $3.08\pm0.13$ & $0.87\pm0.11$ & $3.98\pm0.27$ & $-1.00\pm0.05$ \\
$0.1$ & $3.692$ & $2.35\pm0.39$ & $0.83\pm0.18$ & $3.30\pm0.22$ & $-0.92\pm0.16$ \\
$0.2$ & $3.693$ & $1.94\pm0.30$ & $0.80\pm0.17$ & $2.87\pm0.27$ & $-0.88\pm0.15$ \\
$0.3$ & $3.671$ & $1.92\pm0.24$ & $0.91\pm0.27$ & $2.88\pm0.19$ & $-0.83\pm0.12$ \\
$0.4$ & $3.687$ & $1.72\pm0.25$ & $0.99\pm0.19$ & $2.69\pm0.16$ & $-0.79\pm0.15$ \\
$0.5$ & $3.724$ & $1.48\pm0.26$ & $0.91\pm0.26$ & $2.34\pm0.30$ & $-0.68\pm0.13$ \\
$0.6$ & $3.756$ & $1.15\pm0.31$ & $0.81\pm0.20$ & $2.05\pm0.14$ & $-0.66\pm0.09$ \\
$0.7$ & $3.769$ & $1.08\pm0.34$ & $0.86\pm0.21$ & $2.05\pm0.22$ & $-0.62\pm0.09$ \\
$0.8$ & $3.776$ & $1.07\pm0.27$ & $0.98\pm0.22$ & $2.09\pm0.25$ & $-0.48\pm0.14$ \\
$0.9$ & $3.781$ & $1.17\pm0.04$ & $1.07\pm0.30$ & $2.23\pm0.30$ & $-0.46\pm0.15$ \\
$1.0$ & $3.777$ & $1.08\pm0.08$ & $1.05\pm0.23$ & $2.12\pm0.28$ & $-0.40\pm0.15$ \\
\midrule
$\infty$ & $3.879$ & $0$ & $1.08\pm0.18$ & $1.45\pm0.26$ & NA \\
\bottomrule
\end{tabular}

\vspace{7pt}

\textbf{Digital Typhoon}

\vspace{2pt}
\begin{tabular}{c c c c c c}
\toprule
$\lambda_A$
& MAE
& $\mathrm{mean}|d|$
& $\mathrm{mean}|\hat d^\circ|$
& $\mathrm{RMS}\,\hat q$
& $b_q$ \\
& (hPa) & (hPa) & (hPa) & (hPa) & \\
\midrule
$0$   & $4.103$ & $3.50\pm0.27$ & $1.17\pm0.24$ & $4.38\pm0.67$ & $-0.99\pm0.14$ \\
$0.1$ & $4.062$ & $2.48\pm0.08$ & $0.84\pm0.18$ & $3.21\pm0.34$ & $-1.01\pm0.10$ \\
$0.2$ & $4.074$ & $2.01\pm0.09$ & $0.81\pm0.11$ & $2.88\pm0.20$ & $-0.91\pm0.07$ \\
$0.3$ & $4.089$ & $1.71\pm0.09$ & $0.82\pm0.06$ & $2.66\pm0.09$ & $-0.86\pm0.10$ \\
$0.4$ & $4.104$ & $1.51\pm0.10$ & $0.87\pm0.08$ & $2.56\pm0.09$ & $-0.79\pm0.09$ \\
$0.5$ & $4.129$ & $1.31\pm0.20$ & $0.88\pm0.15$ & $2.36\pm0.14$ & $-0.72\pm0.12$ \\
$0.6$ & $4.138$ & $1.21\pm0.19$ & $0.90\pm0.19$ & $2.27\pm0.12$ & $-0.70\pm0.14$ \\
$0.7$ & $4.146$ & $1.14\pm0.18$ & $0.90\pm0.20$ & $2.18\pm0.11$ & $-0.70\pm0.15$ \\
$0.8$ & $4.167$ & $1.16\pm0.24$ & $1.06\pm0.33$ & $2.23\pm0.23$ & $-0.63\pm0.09$ \\
$0.9$ & $4.177$ & $1.07\pm0.22$ & $1.03\pm0.31$ & $2.23\pm0.23$ & $-0.59\pm0.07$ \\
$1.0$ & $4.180$ & $1.03\pm0.22$ & $1.05\pm0.32$ & $2.16\pm0.25$ & $-0.59\pm0.09$ \\
\midrule
$\infty$ & $4.217$ & $0$ & $1.15\pm0.03$ & $1.54\pm0.06$ & NA \\
\bottomrule
\end{tabular}

\vspace{3pt}

\begin{flushleft}
\footnotesize
History-only reference scale for $\mathrm{mean}|\hat d^\circ|$:
$0.77$\,hPa on ERA5 and $0.87$\,hPa on Digital Typhoon.
\end{flushleft}

\end{table}

\subsection{Purification and probe robustness}
\label{app:purification-full}\label{app:purification-table}

\begin{table}[H]
\centering
\small
\caption{Purification at the reference $\lambda_A=0.3$ (test; seed means over
four seeds, $h\ge12$\,h). $R^2$ is the variance of the correction explained
from history by each probe (largest post-purification value $0.0046$);
$R_h$ is the history-predictable share of correction energy, including the
mean; ``gap'' is the relative Pythagorean residual.}
\label{tab:purification}
\begin{tabular}{l cc c cc c}
\toprule
 & \multicolumn{2}{c}{$R^2(X\to c)$} & &
   \multicolumn{2}{c}{$R^2(X\to\hat c^\circ)$} & \\
\cmidrule{2-3}\cmidrule{5-6}
Probe & ERA5 & DT & & ERA5 & DT & \\
\midrule
ridge on $\varphi(X)$      & $0.150$ & $0.267$ & & $\le0.005$ & $\le0.005$ & \\
MLP $2\times64$            & $0.135$ & $0.263$ & & $\le0.005$ & $\le0.005$ & \\
MLP $2\times256$           & $0.133$ & $0.264$ & & $\le0.005$ & $\le0.005$ & \\
kernel ridge (RBF)         & $0.129$ & $0.249$ & & $\le0.005$ & $\le0.005$ & \\
\midrule
$R_h$ over $12$--$24$\,h
  & $0.249$--$0.273$ & $0.250$--$0.335$ & & & & \\
Pythagoras gap (test)
  & $-3.6\%$ & $-0.2\%$ & & & & \\
\bottomrule
\end{tabular}
\end{table}

\paragraph{Per-horizon quantities.}
Table~\ref{tab:purification-horizon} reports the primary ridge estimates at
each horizon. Over $12$--$24$\,h, the history-predictable energy share
$R_h$ ranges from $0.249$ to $0.273$ on ERA5 and from $0.250$ to $0.335$ on
Digital Typhoon. Thus approximately one quarter to one third of the
correction energy is predictable from pressure history throughout the
informative-horizon range.

\begin{table}[H]
\centering
\small
\caption{Per-horizon history-predictable correction at
$\lambda_A=0.3$ (test; mean $\pm$ std over four seeds for $R_h$).
RMS quantities are seed means in hPa.}
\label{tab:purification-horizon}
\begin{tabular}{l c c c c}
\toprule
Cohort & Horizon & $R_h$ & $\mathrm{RMS}\,\hat q$ & $\mathrm{RMS}\,c$ \\
\midrule
ERA5 & $3$\,h  & $0.298\pm0.056$ & $0.28$ & $0.51$ \\
     & $6$\,h  & $0.315\pm0.033$ & $0.79$ & $1.41$ \\
     & $9$\,h  & $0.295\pm0.035$ & $1.26$ & $2.33$ \\
     & $12$\,h & $0.273\pm0.027$ & $1.74$ & $3.34$ \\
     & $15$\,h & $0.262\pm0.028$ & $2.28$ & $4.46$ \\
     & $18$\,h & $0.255\pm0.024$ & $2.81$ & $5.58$ \\
     & $21$\,h & $0.249\pm0.025$ & $3.30$ & $6.63$ \\
     & $24$\,h & $0.251\pm0.023$ & $3.79$ & $7.57$ \\
\midrule
Digital Typhoon
     & $3$\,h  & $0.356\pm0.095$ & $0.37$ & $0.63$ \\
     & $6$\,h  & $0.411\pm0.016$ & $0.75$ & $1.17$ \\
     & $9$\,h  & $0.372\pm0.014$ & $1.19$ & $1.96$ \\
     & $12$\,h & $0.335\pm0.014$ & $1.67$ & $2.89$ \\
     & $15$\,h & $0.309\pm0.016$ & $2.16$ & $3.90$ \\
     & $18$\,h & $0.289\pm0.008$ & $2.66$ & $4.94$ \\
     & $21$\,h & $0.271\pm0.003$ & $3.10$ & $5.96$ \\
     & $24$\,h & $0.250\pm0.011$ & $3.36$ & $6.71$ \\
\bottomrule
\end{tabular}
\end{table}

At the shortest horizon the correction is small
($0.5$--$0.6$\,hPa RMS), making absolute magnitudes more informative than
energy shares. At $24$\,h, the correction, its history-predictable component
and the purified correction have RMS $7.57$, $3.79$ and $6.73$\,hPa on ERA5
and $6.71$, $3.36$ and $5.80$\,hPa on Digital Typhoon. The Pythagorean
residual on test storms is $-3.6\%$ on ERA5 and $-0.2\%$ on Digital Typhoon,
consistent with approximation error from estimating the projection.


\paragraph{History components as forecasters.}
Table~\ref{tab:history-components} evaluates the two history components of
the reference model  ($\lambda_A=0.3$) as history-only forecasters against the independently
trained anchor $g$. The raw history pathway $f$ is worse than $g$ by
$0.151$\,hPa on ERA5 and $0.202$\,hPa on Digital Typhoon over all horizons,
with intervals excluding zero. After purification, the canonical history
component $\hat f^\circ$ is statistically level with $g$: $+0.000$ and
$+0.010$\,hPa, with intervals including zero over all horizons and at
$h\ge12$\,h. At $h\ge12$\,h, $\mathrm{mean}|\hat d^\circ|$ is $0.91$\,hPa
on ERA5 and $0.82$\,hPa on Digital Typhoon (Table~\ref{tab:sweep}), close
to the history-only reference scales of $0.77$ and $0.87$\,hPa; the
remaining ERA5 difference is consistent with the mean offset discussed in
Appendix~\ref{app:offset}.

\begin{table}[H]
\centering
\small
\caption{History components of the reference StCF ($\lambda_A=0.3$)
evaluated as history-only forecasters against the anchor $g$ (test;
MAE difference from $g$ in hPa, seed mean, $95\%$ paired storm-bootstrap
interval, $R=2{,}000$). Positive values are worse than $g$.}
\label{tab:history-components}
\begin{tabular}{l l cc}
\toprule
Cohort & Horizons & raw branch $f$ & canonical component $\hat f^\circ$\\
\midrule
ERA5            & all          & $+0.151\,[+0.094,+0.212]$ & $+0.000\,[-0.032,+0.032]$\\
                & $h\ge12$\,h  & $+0.204\,[+0.125,+0.289]$ & $+0.007\,[-0.042,+0.054]$\\
\midrule
Digital Typhoon & all          & $+0.202\,[+0.137,+0.270]$ & $+0.010\,[-0.021,+0.042]$\\
                & $h\ge12$\,h  & $+0.295\,[+0.201,+0.393]$ & $+0.025\,[-0.015,+0.067]$\\
\bottomrule
\end{tabular}
\end{table}

\subsection{Attribution reproducibility across seeds}
\label{app:reproducibility}

Let $D(\cdot)$ denote the RMS per-sample disagreement between two independently
trained seeds of the same configuration, averaged over the six seed pairs on
test storms at $h\ge12$\,h, with each seed using its own purification probe.

For the reference StCF at $\lambda_A=0.3$, the purified correction varies
across seeds by $D(\hat c^\circ)=2.10$\,hPa on ERA5 and $1.69$\,hPa on
Digital Typhoon. The corresponding forecast disagreement is
$D(\hat y)=2.19$ and $1.85$\,hPa. By comparison, independently trained
history-only models disagree by approximately $1.2$\,hPa per sample over the
same horizons (Appendix~\ref{app:floor}).

Purification therefore does not remove the variability associated with
retraining the forecasting model. The canonical attribution of an individual
sample should be interpreted as a property of a particular trained model
instance. Aggregate auditability patterns are more stable across seeds:
the alignment statistics reported in Table~\ref{tab:auditability} have seed
standard deviations of only $0.3$--$2.6$ percentage points. We therefore
place more weight on aggregate attribution patterns than on the exact
correction assigned to a single forecast.





\subsection{$L^2$ attribution and MAE: the ERA5 offset}
\label{app:offset}

On ERA5 the canonical drift $\hat d^\circ=\hat f^\circ-g$ has a mean of
$+0.70$\,hPa over $h\ge12$\,h (Table~\ref{tab:offset}). It comes from the
fitted StCF predictor, which forecasts $0.59$\,hPa above the observations on
average, while the reference $g$ is only $0.12$\,hPa below them: the fitted
forecast lies $0.71$\,hPa above $g$, and purification assigns nearly all of
this mean offset to the canonical history component ($+0.70$ of
$+0.71$\,hPa), because the purification probe is fitted with an intercept
and the canonical decomposition is defined through an $L^2$ conditional
mean. This mean offset is consistent with $\mathrm{mean}|\hat d^\circ|$
exceeding the history-only reference scale in Figure~\ref{fig:central}b.
Forecast accuracy, evaluated by MAE, barely registers the offset:
subtracting the training residual mean from the reference StCF forecasts
changes their test MAE by $+0.015$\,hPa on ERA5 and $-0.001$\,hPa on
Digital Typhoon, with intervals including zero (Table~\ref{tab:offset}).
The ERA5 excess is therefore a consequence of the attribution convention;
the direct evidence that $\hat f^\circ$ is not a worse history forecaster is
its MAE comparison with $g$ in Section~\ref{sec:res-anchor}. On Digital
Typhoon the mean canonical drift stays near zero.

\begin{table}[H]
\centering
\small
\caption{Mean signed quantities over $h\ge12$\,h (test, seed means, hPa):
canonical drift of the reference StCF, its forecast residual, and the
residual of the anchor $g$. $\Delta\mathrm{MAE}$ is the change in test MAE
of the reference StCF over $h\ge12$\,h when each horizon's training residual
mean is subtracted from its forecasts (recentred minus original; $95\%$
paired storm-bootstrap interval).}
\label{tab:offset}
\begin{tabular}{l cccc}
\toprule
 & $\mathrm{mean}(\hat d^\circ)$ & $\mathrm{mean}(\hat y-y)$ & $\mathrm{mean}(y-g)$ & $\Delta\mathrm{MAE}$ after recentring\\
\midrule
ERA5            & $+0.70$ & $+0.59$ & $+0.12$ & $+0.015\,[-0.008,+0.038]$\\
Digital Typhoon & $-0.10$ & $+0.05$ & $-0.31$ & $-0.001\,[-0.004,+0.002]$\\
\bottomrule
\end{tabular}
\end{table}

\section{Training-time canonicality}
\label{app:training-canonicality}

Post-hoc purification removes from a fitted correction the component
predictable from history without changing the forecast. We test whether the
same canonicality condition can instead be encouraged during training.

\subsection{Training-time orthogonality experiment}
\label{app:pilots}

\paragraph{Models.}
We use a history-aware correction head that gives the correction proposal
direct access to the pressure representation. The unpenalised model is denoted
C0; C1 is identical in architecture and training setup except for the
orthogonality penalty below. C0 therefore provides the architecture-matched
control for isolating the effect of the penalty. Four seeds are trained on
each cohort.

\paragraph{Orthogonality penalty.}
To discourage the correction from containing components predictable from the
history features, C1 adds
\[
  \mathcal L_\perp
  =
  \left\|
    \Sigma_\varphi^{-1/2}
    \widehat{\E}_B[\varphi(X)c]
  \right\|^2 ,
\]
averaged over horizons. Here $\varphi(X)$ is the history feature map of
Appendix~\ref{app:probes}, including its constant column, and
$\Sigma_\varphi$ is its regularised train-set second moment. The penalty is
used only during training; no projection or purification is applied in the
forward pass. The batch moment is estimated with a U-statistic to avoid the
finite-batch bias of the naive squared batch mean, which would also penalise
the overall magnitude of the correction.

\paragraph{Penalty strength.}
We evaluated $\lambda_\perp\in\{0.3,1,3,10\}$ on validation storms using two
criteria: $R_h\le0.03$ at every informative horizon $h\ge12$\,h and
validation MAE within $0.03$\,hPa of the best run of the same architecture.
No tested weight satisfied both criteria on either cohort. We report
$\lambda_\perp=1$ as the C1 ablation because it substantially reduced
history-predictable correction without the larger accuracy degradation seen
at stronger penalties.

\begin{table}[H]
\centering
\small
\caption{Effect of the training-time orthogonality penalty. C0 is the
unpenalised history-aware control and C1 uses $\lambda_\perp=1$.
Accuracy differences are C1$-$C0, so positive values indicate worse
forecasting accuracy for C1.}
\label{tab:training-orthogonality}
\begin{tabular}{lccc}
\toprule
Cohort
& Reduction in $\mathrm{RMS}\,\hat q$
& $R_h$ at informative horizons
& $\Delta$ MAE (hPa) \\
\midrule
ERA5
& $\sim4\times$
& $0.02$--$0.04$
& $+0.064\,[+0.030,+0.097]$ \\
Digital Typhoon
& $\sim4\times$
& $0.02$--$0.04$
& $-0.004\,[-0.053,+0.042]$ \\
\bottomrule
\end{tabular}
\end{table}

The penalty reduces $\mathrm{RMS}\,\hat q$ by about a factor of four, but
does not attain the canonical target uniformly and incurs an accuracy cost on
ERA5. In these experiments, training-time orthogonality therefore offers no
clear empirical advantage over post-hoc purification, which leaves every
forecast unchanged.

\end{document}